\pdfoutput=1
\documentclass[11pt]{article}

\usepackage[utf8]{inputenc}
\usepackage[T1]{fontenc}
\usepackage{lmodern}
\usepackage{microtype}
\usepackage[letterpaper,margin=1.25in]{geometry} % 6.0 in text width matching all tables/figures
\usepackage{amsmath,amssymb,amsthm,mathtools}
\usepackage{graphicx}
\usepackage{booktabs}
\usepackage{multirow}
\usepackage{array}
\usepackage{tabularx}
\usepackage{enumitem}
\usepackage{float}
\usepackage{natbib}
\bibpunct{(}{)}{;}{a}{,}{,}
\usepackage{xcolor}
\definecolor{linkblue}{RGB}{20,65,130}
\usepackage[colorlinks=true,linkcolor=linkblue,citecolor=linkblue,urlcolor=linkblue]{hyperref}
\usepackage{algorithm}
\usepackage{algpseudocode}
\usepackage{placeins}
\usepackage{fancyhdr}

\hypersetup{
  pdftitle={Closing Equivariance Shortcuts: Per-Channel Normalized Regularization, Cross-Architecture Symmetry Transfer, and Modular Equivariance Buffering},
  pdfauthor={Anas Hajbi}
}

\fancypagestyle{plain}{\fancyhf{}\fancyfoot[C]{\small\thepage}}
\newtheorem{theorem}{Theorem}

\newtheorem{proposition}[theorem]{Proposition}

\theoremstyle{definition}

\newtheorem{remark}[theorem]{Remark}

\newcommand{\R}{\mathbb{R}}
\newcommand{\E}{\mathbb{E}}
\newcommand{\Var}{\mathrm{Var}}
\newcommand{\sg}{\operatorname{sg}}
\newcommand{\op}{\mathrm{op}}
\newcommand{\id}{\mathrm{id}}
\newcommand{\diag}{\operatorname{diag}}
\newcommand{\softmax}{\operatorname{softmax}}
\newcommand{\EffCh}{\mathrm{EffCh}}
\newcommand{\FixFrac}{\mathrm{FixedFrac}}
\newcommand{\SpFrac}{\mathrm{SpatialFrac}}
\newcommand{\Agr}{\mathrm{Agree}}
\newcommand{\LEE}{\mathrm{LEE}}
\newcommand{\Dpat}{D_{\mathrm{pat}}}
\newcommand{\Dpool}{D_{\mathrm{pool}}}
\newcommand{\Dpc}{D_{\mathrm{pc}}}
\newcommand{\Dmap}{D_{\mathrm{map}}}
\newcommand{\Ddiag}{D_{\mathrm{map,diag}}}
\newcommand{\Lequi}{\mathcal{L}_{\mathrm{equi}}}
\newcommand{\Lce}{\mathcal{L}_{\mathrm{CE}}}

\title{\textbf{Closing Equivariance Shortcuts: Per-Channel Normalized Regularization, Cross-Architecture Symmetry Transfer, and Modular Equivariance Buffering}}

\author{Anas Hajbi\\
\small Mohammed VI Polytechnic University (UM6P), Ben Guerir, Morocco\\
\small\texttt{anas.hajbi@um6p.ma}}

\date{}

\begin{document}

\maketitle

\begin{abstract}
Soft equivariance regularization adds a feature-map symmetry penalty to standard backbones without weight tying or inference overhead. We ask when such penalties enforce genuine equivariance, where they belong, and when they help or harm pretrained fine-tuning. First, variance-normalized spatial equivariance losses admit three normalizer exploits: spatial flattening and channel dominance under pooled normalization, a static symmetric carrier under split normalization (understating per-channel flip defect up to $23.5\times$), and stop-gradient collapse. Our per-channel live-variance loss, with participation and static-carrier diagnostics, closes all three without projectors or negatives. Second, controlled $32\times 32$ experiments show that late-stage soft regularization beats trivially mirror-symmetric kernels (a regular-representation G-CNN still wins for CNNs from scratch) and that, in a decoupled parallel CNN--ViT hybrid, the CNN branch restores spatial structure to a positional-embedding-free ViT stream while keeping exact shift equivariance. Third, across 720 ImageNet-pretrained runs under true and misspecified $D_4$ symmetry, the loss cuts feature defect far more than augmentation (94\% vs.\ 19\% median), improves 1\%-label histopathology accuracy across all seeds on MaxViT-T and CoAtNet-0, and exposes a 1\%-label failure mode in monolithic backbones, persisting under true flip symmetry, that modular bridge buffering substantially mitigates.
\end{abstract}

\noindent\textbf{Keywords:} equivariance regularization, normalizer exploits, hybrid CNN--ViT architectures, fine-tuning under symmetry misspecification, geometric deep learning

% ============================================================================
% SECTION 1: INTRODUCTION
% ============================================================================
\section{Introduction}
\label{sec:intro}

Symmetry is among the strongest structural priors in machine learning \citep{bronstein2021geometric}. Enforcing exact group equivariance via group-equivariant or steerable convolutions \citep{cohen2016group,weiler2019general} yields clear gains when training from scratch on strictly symmetric domains. Modern vision pipelines, however, rely largely on pretrained backbones, including convolutional networks \citep{he2016deep}, Vision Transformers \citep{dosovitskiy2021image}, and serial, interleaved, or parallel hybrids \citep{dai2021coatnet,tu2022maxvit,peng2021conformer,chen2022mobileformer}, that are not architecturally equivariant to reflections or rotations, and are fine-tuned on downstream tasks whose true symmetry group may be partial or misspecified.

This motivates \emph{soft equivariance regularization} \citep{finzi2021residual,wang2022approximately,kim2023regularizing,moskalev2023genuine,lee2026ser}, which adds a penalty $\lambda_e \Lequi(\Phi(g\cdot x), \rho_g \Phi(x))$ to the supervised loss $\Lce$ so that a spatial feature map $\Phi$ approximately commutes with an analytical feature-space action $\rho_g$. Unlike inference-time group averaging \citep{basu2023equituning} or learned canonicalizers \citep{kaba2023equivariance,mondal2023equivariant}, soft regularization keeps inference cost at $1\times$ with zero extra deployment modules. Penalizing $d(\rho_g \Phi(x), \Phi(g\cdot x))$ on a spatial map is a standard recipe. However, raw squared error is minimized trivially by shrinking $\|\Phi\| \to 0$, so implementations either normalize by feature variance or replace squared error with a patch-wise contrastive loss such as Soft Equivariance Regularization (SER, \citealp{lee2026ser}).

\paragraph{A single question, three linked parts.}
This paper develops one cohesive account of how to make soft equivariance regularization work reliably in practice, organized around three sequential questions:
\begin{enumerate}[leftmargin=1.5em,itemsep=3pt]
  \item \textbf{Making the loss shortcut-proof (Sections~\ref{sec:prelim}--\ref{sec:theory}, \ref{sec:t1_hack}).} We show that standard variance-normalized equivariance penalties suffer from three distinct normalizer exploits. Under globally pooled total-variance normalization (\texttt{total}), networks flatten spatial maps or pile variance into a handful of channels. Under spatially split global normalization (\texttt{split}), whenever $G$ acts non-transitively on the spatial grid, networks hide an input-independent, $G$-invariant zero-mean pattern inside roughly one sacrificial channel. Global average pooling (GAP) removes zero-mean patterns before the linear head, leaving classification unchanged while driving naive global defect $\Dpat$ down by up to $23.5\times$ relative to true per-channel defect $\Dpc$. Under detached (stop-gradient) denominators, radial gradient reversal contracts features toward zero. We formalize all three mechanisms, pair them with detection diagnostics ($\Dpc$, $\EffCh$, $\FixFrac$), and introduce a calibrated per-channel live-variance objective, $\Lequi^{\mathrm{channel}}$, that closes these three marginal-variance exploits and achieves lower flip defect than SER's loss at our attachment point.
  \item \textbf{Where to put the constraint inside an architecture (Sections~\ref{sec:theory}, \ref{sec:t1_hard}--\ref{sec:t1_gen}).} Using a controlled $32\times 32$ testbed spanning SmallCNN, a parameter-matched regular-representation flip G-CNN (\texttt{FlipGCNN}), TinyViT, and a late-fused parallel CNN--ViT hybrid of the Conformer / Mobile-Former family \citep{peng2021conformer,chen2022mobileformer}, we examine late-stage versus layerwise constraints and cross-branch geometry. Trivial layerwise mirror-symmetric filters discard odd edge detectors, trailing both late-stage $\Lequi^{\mathrm{channel}}$ (where early layers naturally form mirror-paired regular representations) and \texttt{FlipGCNN} (which preserves unconstrained filters in orientation pairs and beats soft-regularized CNNs from scratch). Building on convolutional positional-cue studies \citep{wu2021cvt,chu2023cpvt}, we further characterize how removing positional embeddings yields exact discrete shift equivariance while a parallel CNN branch preserves that exactness and breaks patch-permutation invariance, keeping the hybrid within $0.7$\,pp of baseline under \texttt{RandomCrop} versus a $7.4$\,pp drop for TinyViT.
  \item \textbf{When soft equivariance helps or harms at pretrained scale (Section~\ref{sec:tier2}).} Across a controlled $224\times 224$ ImageNet-pretrained benchmark spanning five backbones (ResNet-50, ViT-S/16, CoAtNet-0, MaxViT-T, and the Parallel Hybrid), four datasets (true-$D_4$ EuroSAT and PCam, and misspecified-$D_4$ CIFAR-100 and Oxford-IIIT Pets), three label fractions ($1\%$, $10\%$, $100\%$), and four arms, we measure the feature-level gap between data augmentation and explicit regularization and map when each arm helps or harms. Dedicated $1\%$-label interventions (a true horizontal-flip control, a $\lambda_e$ sweep, and a matched-weight branch-attachment intervention) show that ultra-low-label collapse in monolithic backbones occurs even under true flip symmetry (likely driven by post-saturation drift once training cross-entropy nears zero, compounded by low image-per-class counts), and show, with a matched-weight intervention, that attaching the loss to the hybrid's fusion bridge rather than its pretrained branches is what reduces that damage.
\end{enumerate}

We do not claim the general spatial-equivariance penalty recipe or the broad parallel CNN--Transformer family as our invention. However, unlike Conformer and Mobile-Former, which couple their streams in every block and are pretrained jointly from scratch, our decoupled late-fusion spatial cross-attention bridge joins two intact backbones (off-the-shelf pretrained ones in Tier~2), which is what enables PE-free shift transfer (Tier~1) and modular equivariance buffering (Tier~2). Our contributions are the normalizer-exploit analysis and calibrated loss, the diagnostic suite, the cross-architecture shift-transfer analysis, and the controlled pretrained fine-tuning and buffering study. Code and full per-seed CSV tables are available at \url{https://github.com/ana55e/equivariance-shortcuts}. Auxiliary analyses of softmax pooled-defect correlation, discrete-to-continuous transfer, and pretrained MaxViT channel de-concentration appear in Appendix~\ref{app:extra}.

% ============================================================================
% SECTION 2: PRELIMINARIES & EXACT DIAGNOSTICS
% ============================================================================
\section{Preliminaries and Equivariance Diagnostics}
\label{sec:prelim}

Let $x \in \mathcal{X} \subset \R^{C_{\mathrm{in}}\times H_{\mathrm{in}}\times W_{\mathrm{in}}}$ be an image drawn from $\mathcal{D}$, and let $G$ be a finite symmetry group acting by spatial coordinate permutations $x \mapsto g\cdot x$ (horizontal flip $\mathbb{Z}_2$, discrete grid-aligned circular shifts $\mathbb{Z}_{H'}\times\mathbb{Z}_{W'}$, or the $8$-element dihedral group $D_4$). Let $\Phi: \mathcal{X} \to \R^{C\times H\times W}$ be a spatial feature map over $M = HW$ sites, followed by global average pooling $\mu(x) = \frac{1}{M}\sum_{u \in \Omega} \Phi(x)_{:,u} \in \R^C$ and a classifier head $z(x) = W\mu(x) + b \in \R^K$ (with an intermediate LayerNorm in Tier~2).

We write $\rho_g = \rho_g^{\mathrm{triv}}$ for the \emph{spatial-permutation (trivial-fiber) representation} $(\rho_g F)_{c,u} = F_{c, g^{-1}\cdot u}$, which is orthogonal on $\R^{C\times M}$, preserves channel indices, and fixes constant spatial vectors $\mathbf{1}_M$. More generally, a \emph{channel-mixing} (e.g., regular) representation acts as $(\rho_g^{\mathrm{mix}} F)_{:,u} = P_g F_{:, g^{-1}\cdot u}$ for an invertible matrix $P_g \in \R^{C\times C}$. Whenever $\Phi$ is equivariant under $\rho_g^{\mathrm{triv}}$, GAP $\mu(x)$ and logits $z(x)$ are strictly $G$-invariant.

\subsection{Orthogonal Splitting and Live/Fixed Variance Decomposition}

Flattening $\Omega$ to $M$ sites for $F = \Phi(x) \in \R^{C\times M}$, split each channel into its spatial mean $\mu_c(x) = \frac{1}{M}\sum_{u=1}^M F_{c,u}$ and zero-mean spatial pattern residual
\begin{equation}
  R_{c,u}(x) = F_{c,u}(x) - \mu_c(x), \qquad \sum_{u=1}^M R_{c,u}(x) = 0.
  \label{eq:pattern_split}
\end{equation}
Further split $R_{c,u}(x)$ across $x \sim \mathcal{D}$ into its \emph{input-independent (fixed) template} $\bar{R}_{c,u} = \E_x[R_{c,u}(x)]$ and its \emph{input-dependent (live) residual} $\tilde{R}_{c,u}(x) = R_{c,u}(x) - \bar{R}_{c,u}$.

\begin{remark}[Orthogonal decompositions]
\label{rem:split}
Because $\sum_{u=1}^M R_{c,u}(x) = 0$, $\rho_g \mathbf{1}_M = \mathbf{1}_M$, and $\E_x[\tilde{R}_{c,u}(x)] = 0$, standard Pythagorean and bias--variance orthogonality give, for every channel $c$ and $F_g = \Phi(g\cdot x) = \mu_g \otimes \mathbf{1}_M + R_g$:
\begin{align}
  E_{\mathrm{tot},c}(g) \coloneqq \E_{x,u}\!\left[(F_{g,c,u} - (\rho_g F)_{c,u})^2\right]
  &= \underbrace{\E_x\!\left[(\mu_{g,c} - \mu_c)^2\right]}_{E_{\mathrm{pool},c}(g)}
   + \underbrace{\E_{x,u}\!\left[(R_{g,c,u} - (\rho_g R)_{c,u})^2\right]}_{E_{\mathrm{pat},c}(g)}, \label{eq:pythagorean}\\
  v_c^{\mathrm{tot}} \coloneqq \E_{x,u}\!\left[R_{c,u}(x)^2\right]
  &= \underbrace{\E_{x,u}\!\left[(R_{c,u}(x) - \bar{R}_{c,u})^2\right]}_{v_c^{\mathrm{live}}}
   + \underbrace{\frac{1}{M}\sum_{u=1}^M \bar{R}_{c,u}^2}_{v_c^{\mathrm{fix}}}, \label{eq:live_fix}
\end{align}
and $\Var_{x,u}(F_{c,u}) = v_c^{\mathrm{pool}} + v_c^{\mathrm{tot}} = v_c^{\mathrm{pool}} + v_c^{\mathrm{live}} + v_c^{\mathrm{fix}}$, where $v_c^{\mathrm{pool}} = \Var_x(\mu_c(x))$.
\end{remark}

\subsection{Diagnostic Suite}
\label{sec:diagnostics}

All defects are evaluated on held-out test images and normalized by $2\times$ variance so that an exactly equivariant map reads $0.0$, while two independent identically distributed maps read $1.0$ whenever their shared spatial template vanishes ($\bar{R} = 0$, i.e., exact for $\Dpc$ after subtracting $\bar{R}$ and for $\Dpat$ when $\FixFrac = 0$):
\begin{itemize}[leftmargin=1.5em,itemsep=3pt]
  \item \textbf{Naive global pattern defect ($\Dpat$) vs.\ active-channel defects ($\Dpc$, $\Dpool^{\mathrm{pc}}$):}
  Whereas the training objective~\eqref{eq:loss_channel} uses smooth additive denominator floors $\tau_p, \tau_m$ for differentiability, held-out evaluation omits additive bias in the denominator and averages strictly over non-degenerate active channels $\mathcal{C}_{\mathrm{act}}^{\mathrm{live}} = \{c : v_c^{\mathrm{live}} > 10^{-4}\overline{v^{\mathrm{live}}}\}$ and $\mathcal{C}_{\mathrm{act}}^{\mathrm{pool}} = \{c : v_c^{\mathrm{pool}} > 10^{-4}\overline{v^{\mathrm{pool}}}\}$:
  \begin{align}
    \Dpat(\Phi; g) &= \frac{\frac{1}{C}\sum_{c=1}^C E_{\mathrm{pat},c}(g)}{2\,\overline{v^{\mathrm{tot}}}}, \qquad
    \Dpc(\Phi; g) = \frac{1}{|\mathcal{C}_{\mathrm{act}}^{\mathrm{live}}|}\sum_{c \in \mathcal{C}_{\mathrm{act}}^{\mathrm{live}}} \frac{E_{\mathrm{pat},c}(g)}{2\,v_c^{\mathrm{live}}}, \nonumber\\
    \Dpool^{\mathrm{pc}}(\Phi; g) &= \frac{1}{|\mathcal{C}_{\mathrm{act}}^{\mathrm{pool}}|}\sum_{c \in \mathcal{C}_{\mathrm{act}}^{\mathrm{pool}}} \frac{E_{\mathrm{pool},c}(g)}{2\,v_c^{\mathrm{pool}}}.
    \label{eq:defects}
  \end{align}
  For a group $G$, $\Dpc^G$ and $\Dpool^{\mathrm{pc},G}$ average over $g \in G \setminus \{e\}$. (Because $\mathcal{C}_{\mathrm{act}}^{\mathrm{live}}$ uses a mean-coupled threshold, extreme single-channel dominance can push weaker channels below threshold, which $\EffCh$ detects immediately. In the accompanying Tier-1 CSV tables, \texttt{Dpooled} is the channel-pooled rather than per-channel pooled defect, with variances computed within evaluation batches of $500$ images, whereas all Tier-2 pooled-defect analyses use per-channel $\Dpool^{\mathrm{pc}}$ in~\eqref{eq:defects}.)
  \item \textbf{Exploit-detection metrics:} Writing $p_c = v_c^{\mathrm{tot}} / \sum_{j=1}^C v_j^{\mathrm{tot}}$, we audit effective channel participation $\EffCh$, static template share $\FixFrac$, spatial energy fraction $\SpFrac$, and variance ratio:
  \begin{align}
    \EffCh(\Phi) &= \frac{1}{C \sum_{c=1}^C p_c^2} \in \left[\tfrac{1}{C},\, 1\right], &
    \FixFrac(\Phi) &= \frac{\sum_{c=1}^C v_c^{\mathrm{fix}}}{\sum_{c=1}^C v_c^{\mathrm{tot}}} \in [0, 1], \label{eq:health_metrics}\\
    \SpFrac(\Phi) &= \frac{\overline{v^{\mathrm{tot}}}}{\overline{v^{\mathrm{pool}}} + \overline{v^{\mathrm{tot}}}} \in [0, 1], &
    \mathrm{VarRatio}(\Phi) &= \frac{\overline{v^{\mathrm{tot}}}(\Phi)}{\overline{v^{\mathrm{tot}}}(\Phi_{\mathrm{none}})}. \nonumber
  \end{align}
  A run is flagged as collapsed if $\mathrm{VarRatio} < 0.1$.
  \item \textbf{Channel-mixing defects ($\Dmap$ vs.\ $\Ddiag$):} Following \citet{lenc2015understanding}, we split the test set into disjoint halves, fit a ridge-regularized linear map $M_g \in \R^{C\times C}$ predicting $R_g(x)$ from $\rho_g R(x)$ on half one, and report unexplained live variance on active channels on half two: $\Dmap$ permits full channel mixing $M_g$, whereas $\Ddiag$ restricts $M_g$ to be diagonal. Observing $\Dmap \ll \Ddiag$ directly identifies a channel-permuting representation.
  \item \textbf{Continuous Lie-derivative equivariance error ($\LEE$):} Following \citet{gruver2023lie}, for a one-parameter continuous subgroup $\psi_t$ (continuous rotation or sub-pixel translation), we compute the per-class mean squared directional derivative
  \begin{equation}
    \LEE_{\psi}(f) = \E_x\!\left[\frac{1}{K}\left\|\frac{f(\psi_\varepsilon\cdot x) - f(\psi_{-\varepsilon}\cdot x)}{2\varepsilon}\right\|_2^2\right]
    \label{eq:lee}
  \end{equation}
  on output probabilities $p(x) = \softmax(z(x))$. Related representation scores include SER's cosine similarity \citep{lee2026ser} and subspace-based SEIS \citep{lin2026seis}. Our suite adds per-channel live-variance calibration coupled with explicit channel-participation and static-carrier checks.
\end{itemize}

% ============================================================================
% SECTION 3: ANALYTICAL FRAMEWORK
% ============================================================================
\section{Analytical Framework}
\label{sec:theory}

We analyze the three normalizer exploits and their closure (Proposition~\ref{prop:hacking}), the odd/even filter-bandwidth trade-off (Remark~\ref{rem:bandwidth}), PE-free shift transfer in the parallel hybrid (Proposition~\ref{prop:hybrid_shift}), and a working hypothesis for modular buffering during pretrained fine-tuning. Full proofs of Propositions~\ref{prop:hacking} and~\ref{prop:hybrid_shift} appear in Appendix~\ref{app:proofs}.

\subsection{Normalizer Exploitation Pathways and Closure by $\Lequi^{\mathrm{channel}}$}

Consider variance-normalized soft equivariance objectives on clean target view $F = \Phi(x)$ (detached via stop-gradient $\sg(\cdot)$) and transformed student view $F_g = \Phi(g\cdot x)$:
\begin{align}
  \Lequi^{\mathrm{total}}(F, F_g; g) &= \frac{\E_{x,u,c}\!\left[(F_{g,c,u} - \sg(\rho_g F)_{c,u})^2\right]}{2\,\overline{\Var}_{x,u}(F_g) + \epsilon}, \label{eq:loss_total}\\
  \Lequi^{\mathrm{split}}(F, F_g; g) &= \underbrace{\frac{\E_{x,u,c}\!\left[(R_{g,c,u} - \sg(\rho_g R)_{c,u})^2\right]}{2\,\overline{v^{\mathrm{tot}}}(F_g) + \epsilon}}_{\Lequi^{\mathrm{split,pat}}}
  + \underbrace{\frac{\E_{x,c}\!\left[(\mu_{g,c} - \sg(\mu)_c)^2\right]}{2\,\overline{v^{\mathrm{pool}}}(F_g) + \epsilon}}_{\Lequi^{\mathrm{split,pool}}}, \label{eq:loss_split}\\
  \Lequi^{\mathrm{channel}}(F, F_g; g) &= \frac{1}{C}\sum_{c=1}^C \frac{\E_{x,u}\!\left[(R_{g,c,u} - \sg(\rho_g R)_{c,u})^2\right]}{2\,v_c^{\mathrm{live}}(F_g) + \tau_p}
  + \frac{1}{C}\sum_{c=1}^C \frac{\E_{x}\!\left[(\mu_{g,c} - \sg(\mu)_c)^2\right]}{2\,v_c^{\mathrm{pool}}(F_g) + \tau_m}, \label{eq:loss_channel}
\end{align}
with $v_c^{\mathrm{live}}(F_g) = \E_{x,u}[(R_{g,c,u} - \E_x[R_{g,c,u}])^2]$ and detached floors $\tau_p = 10^{-3}\sg(\overline{v^{\mathrm{live}}}(F_g)) + \epsilon$ and $\tau_m = 10^{-3}\sg(\overline{v^{\mathrm{pool}}}(F_g)) + \epsilon$, where $\epsilon = 10^{-8}$.

\begin{proposition}[Normalizer Exploits and Closure by $\Lequi^{\mathrm{channel}}$]
\label{prop:hacking}
Let $\Phi: \mathcal{X} \to \R^{C\times M}$ ($C \ge 2$, $v_c^{\mathrm{live}} > 0$ for all $c$, $\overline{v^{\mathrm{pool}}} > 0$) feed GAP and a linear head $z(x) = W\mu(x) + b$, with aggregate pattern error $\overline{E_{\mathrm{pat}}}(g) > 0$. Then:
\begin{enumerate}[label=(\alph*),leftmargin=1.8em,itemsep=3pt]
  \item \textbf{Spatial flattening and channel dominance under $\Lequi^{\mathrm{total}}$:}
  Rescaling $\Phi_c \mapsto \alpha \mu_c \otimes \mathbf{1}_M + R_c$ with $W \mapsto \alpha^{-1} W$ ($\alpha > 1$) preserves $z(x)$ identically for all $x$, leaves $\Dpc$ unchanged, drives $\SpFrac = O(\alpha^{-2}) \to 0$, and sends $\Lequi^{\mathrm{total}} \to \overline{E_{\mathrm{pool}}}(g)/(2\overline{v^{\mathrm{pool}}})$ (so $\Lequi^{\mathrm{total}} = O(\alpha^{-2}) \to 0$ whenever $E_{\mathrm{pool}} = 0$). Alternatively, if there exists a channel $c^*$ with $E_{\mathrm{tot},c^*}(g) = 0$ and $v_{c^*}^{\mathrm{tot}} > 0$ (while $\sum_{c \neq c^*} E_{\mathrm{pat},c}(g) > 0$), amplifying $\Phi_{c^*} \mapsto \alpha \Phi_{c^*}$ with $W_{:,c^*} \mapsto \alpha^{-1} W_{:,c^*}$ preserves $z(x)$ identically and drives $\Lequi^{\mathrm{total}} = O(\alpha^{-2}) \to 0$ and $\EffCh = 1/C + O(\alpha^{-2})$ with unchanged $\Dpc$ on the remaining $C-1$ channels and no static template required.
  \item \textbf{Zero-cost static symmetric-carrier injection under $\Lequi^{\mathrm{split}}$:}
  Suppose $G$ does not act transitively on the spatial grid $\Omega$ (i.e., $|\Omega / G| \ge 2$, as holds for reflections on any grid with $M \ge 3$ and for $D_4$ on any $n\times n$ grid with $n \ge 3$, though not for discrete circular shifts $T_s$, which act transitively on $\Omega$). Then there exists a non-zero, zero-mean, $G$-invariant spatial pattern $s^* \in \R^M$ ($\sum_u s^*_u = 0$, $\rho_g s^* = s^*$ for all $g \in G$). Fixing any channel $c^*$ and setting
  \begin{equation}
    \widetilde{\Phi}_{c}(x) = \Phi_c(x) + \gamma\,\mathbf{1}_{c = c^*}\,s^*, \qquad \gamma > 0,
    \label{eq:carrier_injection}
  \end{equation}
  produces identical pooled vectors $\tilde{\mu}(x) = \mu(x)$, identical logits $z(x)$ and $\Lce$, identical pooled term $\Lequi^{\mathrm{split,pool}}$, and identical true defect $\Dpc(\widetilde{\Phi}; g) = \Dpc(\Phi; g)$ for every $\gamma > 0$. Yet as $\gamma \to \infty$,
  \begin{equation}
    \Dpat(\widetilde{\Phi}; g) = O(\gamma^{-2}) \to 0, \quad
    \EffCh(\widetilde{\Phi}) = \frac{1}{C} + O(\gamma^{-2}), \quad
    \FixFrac(\widetilde{\Phi}) = 1 - O(\gamma^{-2}),
    \label{eq:carrier_asymptotics}
  \end{equation}
  so $\Dpc / \Dpat = \Omega(\gamma^2)$ grows arbitrarily large while the spatial-pattern term $\Lequi^{\mathrm{split,pat}} = O(\gamma^{-2}) \to 0$ (driving total $\Lequi^{\mathrm{split}} \to 0$ whenever $E_{\mathrm{pool}} = 0$).
  \item \textbf{Radial gradient sign reversal (live vs.\ detached denominator):}
  For student vector $u \in \R^d \setminus \{0\}$ and fixed target $\bar{u}$ with $\|u\|_2 = \|\bar{u}\|_2 = \sqrt{v}$ and cosine similarity $c = \langle u, \bar{u}\rangle / v \in [-1, 1]$, compare $\ell_{\mathrm{live}}(\alpha) = \|\alpha u - \bar{u}\|_2^2 / (2\alpha^2 v)$ against $\ell_{\mathrm{det}}(\alpha) = \|\alpha u - \bar{u}\|_2^2 / (2v)$. At $\alpha = 1$,
  \begin{equation}
    \ell_{\mathrm{live}}'(1) = -(1 - c) \le 0, \qquad \ell_{\mathrm{det}}'(1) = +(1 - c) \ge 0.
    \label{eq:radial_grad}
  \end{equation}
  With a detached floor $\tau > 0$ in $\ell_{\mathrm{live},\tau}(\alpha) = \|\alpha u - \bar{u}\|_2^2 / (2\alpha^2 v + \tau)$, $\ell_{\mathrm{live},\tau}'(1) = \frac{2v(1-c)(\tau - 2v)}{(2v+\tau)^2}$, which remains outward-pushing whenever $2v > \tau$ and flips contractive only on nearly dead channels ($2v < \tau$). Conversely, gradient descent on $\ell_{\mathrm{det}}$ contracts $\|u\|_2$ whenever $c < 1$. With denominator $2\beta_t^2 v + \epsilon$ along $u_t = \beta_t u$ ($\beta_t > 0$), $\|\nabla_{u_t} \ell_{\mathrm{det}}\|_2$ peaks at $\sqrt{(1-c)/\epsilon}$ when $\beta_t = \sqrt{\epsilon/(2v)}$ (an $O(\epsilon^{-1/2})$ gradient surge that overwhelms bounded $\nabla \Lce$ as $\epsilon \to 0^+$). Under self-tracking ($\bar{u} = \sg(\rho_g F)$), $\alpha = 1$ holds at every step while $c < 1$, preventing radial collapse under $\ell_{\mathrm{live}}$ while explaining $\mathrm{VarRatio} > 1$ growth (checked by weight decay and normalization layers).
  \item \textbf{Invariance and active-channel certification by $\Lequi^{\mathrm{channel}}$:}
  In the negligible-floor limit $\tau_p, \tau_m \to 0^+$, $\Lequi^{\mathrm{channel}}$ is strictly invariant to: (i)~positive per-channel rescalings $\Phi_c \mapsto a_c \Phi_c$, (ii)~additive static $G$-invariant templates $\Phi_c(x) \mapsto \Phi_c(x) + s_c$, and (iii)~independent rescaling of $\mu_c$ vs.\ $R_c$. For any $\tau_p, \tau_m > 0$ and $\delta \in (0, 1)$, if $\Lequi^{\mathrm{channel}} \le \varepsilon$ under $g\cdot x \overset{d}{=} x$, then the floored channel averages satisfy $\frac{1}{C}\sum_c E_{\mathrm{pat},c}(g)/(2v_c^{\mathrm{live}}+\tau_p) \le \varepsilon$ and $\frac{1}{C}\sum_c E_{\mathrm{pool},c}(g)/(2v_c^{\mathrm{pool}}+\tau_m) \le \varepsilon$, and by Markov's inequality at least a $(1-\delta)$-fraction of channels satisfy floored per-channel pattern defect $\le \varepsilon / \delta$ (non-vacuous whenever $v_c^{\mathrm{live}} \gg \tau_p$).
\end{enumerate}
\end{proposition}

\paragraph{Scope and residual failure modes.}
Parts~(a) and~(b) separate the two empirical signatures cleanly: \texttt{total} concentrates channels or flattens spatial maps, whereas \texttt{split} injects a single-channel static carrier toward $\EffCh \approx 1/C$ and $\FixFrac \to 1$. Two subtle caveats remain outside marginal per-channel variance normalization. First, for finite mean-coupled floors $\tau_p = 10^{-3}\sg(\overline{v^{\mathrm{live}}}) + \epsilon$, an arbitrarily inflated channel can indirectly raise $\tau_p$ for weaker channels. Stopping gradients through $\tau_p$ blocks direct optimization of this path during training, auditing $\EffCh$ detects it post hoc, and replacing the mean with a channelwise median removes even this weak coupling. Second, $\Lequi^{\mathrm{channel}}$ does not by itself preclude an \emph{input-dependent (live)} zero-mean equivariant carrier added across channels or cross-channel spectral rank collapse (many identical copies of one equivariant channel). Evaluating downstream classification accuracy alongside spectral effective rank (e.g., RankMe, \citealp{garrido2023rankme}) complements our marginal diagnostics. When student and target views have matched per-channel live variance, each term in~\eqref{eq:loss_channel} reduces to $\approx 1 - \mathrm{corr}_c(R_{g,c}, \rho_g R_c)$, connecting in standardization spirit to Barlow Twins \citep{zbontar2021barlow} while extending per-channel standardization to spatial feature maps with an analytical group action, pattern/pooled splitting, and a live student denominator. Algorithm~\ref{alg:channel_equi} gives the training step used throughout.

\begin{algorithm}[t]
\caption{Per-Channel Live-Variance Soft Equivariance Training Step ($\Lequi^{\mathrm{channel}}$)}
\label{alg:channel_equi}
\begin{algorithmic}[1]
\Require Minibatch $(x, y)$, group $G$, attachment point(s) $\mathcal{A}$, weight $\lambda_e$, ramp $T_{\mathrm{ramp}}$, step $t$, arm $\in \{\texttt{equi}, \texttt{augequi}\}$.
\If{arm is \texttt{augequi}}
  \State Sample $a \sim \mathrm{Uniform}(G_{\mathrm{aug}})$ and set $x \leftarrow a \cdot x$ (per-image for flip/$D_4$, batch-shared over $\{e\} \cup G_{\mathrm{pair}}$ for Tier-1 shift).
\EndIf
\State Sample one shared $g \sim \mathrm{Uniform}(G_{\mathrm{pair}})$ for the batch ($G \setminus \{e\}$, or $8$ one-cell shifts in Tier~1).
\State Batched forward pass on $[x;\, g\cdot x] \mapsto (\text{logits}, \text{logits}_g)$ and stage maps $\{(F^{(k)}, F_g^{(k)})\}_{k \in \mathcal{A}}$.
\State $\Lce \leftarrow \mathrm{CrossEntropy}(\text{logits}, y)$ \Comment{Supervised loss on first view only}
\State $\Lequi \leftarrow 0$
\For{$k \in \mathcal{A}$}
  \State Split $F^{(k)} = \mu \otimes \mathbf{1}_M + R$ and $F_g^{(k)} = \mu_g \otimes \mathbf{1}_M + R_g$ via~\eqref{eq:pattern_split}.
  \State $e_p = \mathrm{mean}_{b,u}[(R_g - \sg(\rho_g R))^2]$, \quad $e_m = \mathrm{mean}_b[(\mu_g - \sg(\mu))^2]$.
  \State $v_p = \mathrm{mean}_{b,u}[(R_g - \mathrm{mean}_b[R_g])^2]$, \quad $v_m = \Var_b(\mu_g)$.
  \State $\tau_p = 10^{-3}\sg(\mathrm{mean}_c[v_p]) + 10^{-8}$, \quad $\tau_m = 10^{-3}\sg(\mathrm{mean}_c[v_m]) + 10^{-8}$.
  \State $\Lequi \leftarrow \Lequi + \mathrm{mean}_c[e_p / (2v_p + \tau_p)] + \mathrm{mean}_c[e_m / (2v_m + \tau_m)]$.
\EndFor
\State $w_t \leftarrow \min(1,\, t / T_{\mathrm{ramp}})$, and update parameters with $\nabla(\Lce + w_t \lambda_e \Lequi)$.
\end{algorithmic}
\end{algorithm}

\subsection{Layerwise Trivial Constraints vs.\ Regular-Representation Mirror Pairs}

\begin{remark}[Odd/even kernel decomposition and mirror pairing]
\label{rem:bandwidth}
Because horizontal reflection $h$ on $k\times k$ kernels satisfies $h^2 = \id$, $\R^{k\times k}$ splits orthogonally into even ($\mathcal{V}_+$, dimension $k\lceil k/2\rceil$) and odd ($\mathcal{V}_-$, dimension $k\lfloor k/2\rfloor$) eigenspaces. Enforcing layerwise trivial flip equivariance via $W \mapsto \frac{1}{2}(W + h\cdot W)$ annihilates $\mathcal{V}_-$ identically (removing all vertical-edge / horizontal-gradient detectors: $33\%$ of the kernel's degrees of freedom $\dim \mathcal{V}_-/k^2$ for $k=3$, $50\%$ for $k=4$). By contrast, a regular-representation layer of mirror filter pairs $(w_i, h\cdot w_i)_{i=1}^m$ \citep{cohen2016group} retains the full span $\mathcal{V}_+ \oplus \mathcal{V}_-$ and transforms by channel swapping $P_h = I_m \otimes \begin{psmallmatrix}0&1\\1&0\end{psmallmatrix}$ (up to channel ordering, yielding $\Dmap = 0$ with $\Ddiag > 0$ whenever $w_i$ mixes even and odd components, $w_i \notin \mathcal{V}_+ \cup \mathcal{V}_-$, or an odd filter $w_i \in \mathcal{V}_-$ passes through a sign-asymmetric nonlinearity such as ReLU), before collapsing to trivial equivariance only at a late symmetric readout or orientation-pooling layer.
\end{remark}

Remark~\ref{rem:bandwidth} explains three empirical phenomena tested in Section~\ref{sec:t1_hard}: (1)~late-stage $\Lequi^{\mathrm{channel}}$ beats trivial mirror-kernel constraints because early layers keep mirror pairs ($\Dmap \ll \Ddiag$), (2)~attaching $\Lequi^{\mathrm{channel}}$ to early branches re-imposes the odd-mode restriction and lowers accuracy, and (3)~a regular-representation flip G-CNN avoids the restriction altogether.

\subsection{Exact Shift Equivariance in PE-Free Parallel Cross-Attention Hybrids}

Prior work has shown that convolutional projections or conditional encodings can replace explicit positional embeddings in Vision Transformers \citep{wu2021cvt,chu2023cpvt}. We formalize the exact shift-group behavior of a late-fused parallel hybrid combining a circularly padded stride-$s$ CNN $\mathcal{F}_{\mathrm{CNN}}$ and a PE-free stride-$s$ ViT $\mathcal{F}_{\mathrm{ViT}}^{\mathrm{noPE}}$ via bidirectional cross-attention $A_{\mathrm{c2v}} = \mathrm{MHA}(Q_{\mathrm{CNN}}, K_{\mathrm{ViT}}, V_{\mathrm{ViT}})$ and $A_{\mathrm{v2c}} = \mathrm{MHA}(Q_{\mathrm{ViT}}, K_{\mathrm{CNN}}, V_{\mathrm{CNN}})$, followed by concatenation and circular $3\times 3$ conv+GroupNorm fusion layers yielding $\Phi_{\mathrm{fused}}$.

\begin{proposition}[Exact $T_s$-Equivariance and Symmetry-Group Separation]
\label{prop:hybrid_shift}
Let $T_s = \mathbb{Z}_{H'}\times\mathbb{Z}_{W'}$ be the group of stride-$s$-aligned circular shifts acting on the $M = H'W'$ token grid by permutation matrices $\Pi_g$. Using the standard permutation equivariance of multi-head attention without positional encodings \citep{vaswani2017attention}:
\begin{enumerate}[label=(\roman*),leftmargin=1.8em,itemsep=2pt]
  \item $\Phi_{\mathrm{fused}}$ is exactly $T_s$-equivariant: $\Phi_{\mathrm{fused}}(g\cdot x) = \rho_g \Phi_{\mathrm{fused}}(x)$ for all $g \in T_s$ ($\Dpc(\Phi_{\mathrm{fused}}; g) = 0$).
  \item Whereas standalone $\mathcal{F}_{\mathrm{ViT}}^{\mathrm{noPE}} + \mathrm{GAP}$ is strictly invariant to all $M!$ patch permutations in $S_M$, for generic weights and inputs a multi-layer CNN branch with non-degenerate kernels whose receptive fields strictly exceed patch stride $s$ (so outputs depend on pixels across adjacent patch boundaries) coupled through a non-degenerate cross-attention bridge breaks $S_M$ down to the translation subgroup $T_s \subsetneq S_M$, supplying relative spatial layout to both cross-attention streams.
\end{enumerate}
\end{proposition}

\subsection{Working Hypothesis: Modular Buffering During Pretrained Fine-Tuning}
\label{sec:buffer_hyp}

Write a fine-tuned feature map as $\Phi(x; \theta_{\mathrm{pre}}, \theta_{\mathrm{new}}) = \Psi(b(x; \theta_{\mathrm{pre}});\, \theta_{\mathrm{new}})$ and let $\Delta_g(\Phi)(x) = \Phi(g\cdot x) - \rho_g \Phi(x)$ be the equivariance defect vector in $L^2(\mathcal{D})$. In a monolithic backbone ($\Psi = \id$) that is $L_b$-Lipschitz from parameter space into both $L^2(\mathcal{D})$ and $L^2(g\cdot\mathcal{D})$ (the law of $g\cdot x$, which coincides with $\mathcal{D}$ when $g$ is a true symmetry), driving $\|\Delta_g(b)\|_{L^2}$ from $\|\Delta_g(b_0)\|_{L^2}$ down to $\delta$ forces a minimum backbone displacement $\|\theta_{\mathrm{pre}} - \theta_{\mathrm{pre}}^{(0)}\|_2 \ge (\|\Delta_g(b_0)\|_{L^2} - \delta)/(2L_b)$ (since $\|\Delta_g(b) - \Delta_g(b_0)\|_{L^2} \le 2L_b\|\theta_{\mathrm{pre}} - \theta_{\mathrm{pre}}^{(0)}\|_2$ by unitarity of $\rho_g$). When labeled data are scarce, large parameter displacements can distort pretrained features \citep[cf.][]{kumar2022finetuning}.

In a modular hybrid with a freshly initialized fusion bridge $\Psi(\cdot;\,\theta_{\mathrm{new}})$ trained at a higher learning rate ($\eta_{\mathrm{new}} = \kappa\,\eta_{\mathrm{pre}}$, $\kappa = 10$ in Tier~2), our \emph{working hypothesis} is that the bridge can absorb a large fraction of the equivariance penalty at $\Phi_{\mathrm{fused}}$, leaving pretrained branch weights closer to $\theta_{\mathrm{pre}}^{(0)}$. Because Tier~2 holds $\kappa = 10$ fixed and uses AdamW (whose per-parameter adaptive rescaling does not obey simple linear gradient flow), we treat differential-LR routing strictly as an untested working hypothesis rather than a theorem. Our direct causal intervention in Section~\ref{sec:t2_causal} varies \emph{where} the loss attaches (fused bridge alone vs.\ fused plus branches at matched total weight).

% ============================================================================
% SECTION 4: EXPERIMENTAL DESIGN
% ============================================================================
\section{Experimental Design}
\label{sec:protocol}

We evaluate our analysis across a two-tier factorial benchmark summarized in Table~\ref{tab:protocol_overview}. All headline numbers report 3-seed means $\pm$ standard deviations across paired splits.

\begin{table}[tbp]
\centering
\caption{Factorial design of the two-tier benchmark (3 random seeds on paired splits). Every Tier-1 run is scored on trainable (\texttt{flip}, \texttt{shift4}) and held-out (\texttt{vflip}, \texttt{rot90}, \texttt{shift8}, $\LEE$) symmetries, and every Tier-2 run is scored on all $7$ non-identity $D_4$ elements, unseen continuous rotations ($15^\circ, 30^\circ, 45^\circ$), and continuous $\LEE$.}
\label{tab:protocol_overview}
\footnotesize
\begin{tabularx}{\textwidth}{@{}p{1.32in} >{\raggedright\arraybackslash}X p{1.62in}@{}}
\toprule
\textbf{Tier / Study} & \textbf{Factorial Design} & \textbf{Purpose} \\
\midrule
\multicolumn{3}{@{}l}{\textit{Tier 1: Controlled $32\times 32$ Mechanistic Lab (60 epochs, 300 epochs on C10-$5\mathrm{k}$, AdamW, 3 seeds)}} \\
\quad Loss / normalizer & 3 archs $\times$ \{flip, shift\} $\times$ \{\texttt{total}, \texttt{split}, \texttt{ser}, \texttt{channel}\} & Exploits, closure, SER comparison \\
\quad Hard \& G-CNN & \texttt{hardflip}, \texttt{hardshift}, \texttt{gflip} $\times$ \{C10-50k, C10-5k, \texttt{bcrop}\} & Bandwidth tax, PE-free shift \\
\quad Attachment $\phi$ & Parallel Hybrid $\times$ \{\texttt{fused}, \texttt{both}\} (flip \texttt{channel}) & Early vs.\ late attachment \\
\quad Regimes \& seam & C10 \texttt{bcrop}, C10 \texttt{zfill}, C10-$5\mathrm{k}$ (300 ep), C100 (\texttt{bcrop}) & Generality \& protocol controls \\
\midrule
\multicolumn{3}{@{}l}{\textit{Tier 2: Pretrained $224\times 224$ Benchmark (2,000 steps, ImageNet-1k weights, 3 seeds)}} \\
\quad Main $D_4$ grid (720) & 4 datasets $\times$ 5 backbones $\times$ 3 fractions $\times$ 4 arms & True vs.\ misspecified $D_4$ \\
\quad Flip control & \texttt{t2\_flip}: 2 datasets $\times$ 3 backbones $\times$ 3 arms ($f=0.01$) & Separate drift vs.\ false group \\
\quad $\lambda_e$ sweep & 3 datasets $\times$ 3 backbones $\times$ $\lambda_e \in \{0.1, 0.3\}$ (\texttt{equi}, $f=0.01$) & Regularization strength \\
\quad Buffering test & Par.\ Hybrid $\times$ 2 datasets $\times$ \{\texttt{both} ($1{+}1{+}1$), \texttt{fused} ($\lambda_e{=}3$)\} & Causal test of branch anchoring \\
\bottomrule
\end{tabularx}
\end{table}

\subsection{Tier 1: Controlled $32\times 32$ Mechanistic Laboratory}

All Tier-1 convolutions use circular padding, GroupNorm \citep{wu2018group}, and $4\times 4$ stride-2 downsampling so flips and $90^\circ$ rotations map the $8\times 8$ output grid onto itself without BatchNorm or striding/aliasing confounds \citep{azulay2019deep,zhang2019making}. Models are parameter-matched ($311\mathrm{k}$--$369\mathrm{k}$): \textbf{SmallCNN} ($348\mathrm{k}$ on C10, exact $4$-pixel shift equivariance), \textbf{FlipGCNN} (\texttt{--hard gflip}, $343\mathrm{k}$, the standard regular-representation horizontal-flip G-CNN of \citet{cohen2016group} with $45\to 45\to 90\to 90$ two-orientation fields, orientation-tied GroupNorm, and orientation max-pooling at stage readouts), \textbf{TinyViT} ($311\mathrm{k}$, $4\times 4$ patches, dim $96$, depth $4$, learned 2D PE, mean-token GAP), and \textbf{Parallel Hybrid} ($363\mathrm{k}$, parallel SmallCNN width $40$ and TinyViT dim $64$/depth $3$ fused by bidirectional 4-head cross-attention and two circular $3\times 3$ conv+GroupNorm layers producing $\Phi_{\mathrm{fused}}$). Trivial hard controls tie every conv kernel (\texttt{MirrorKernel}) and ViT positional grid (\texttt{MirrorGrid}) to be mirror-symmetric (\texttt{hardflip}), or drop positional embeddings (\texttt{hardshift}). Pre-training sanity gates assert $D < 10^{-6}$ in float32 on all hard-equivariant models (with observed defects $< 10^{-12}$ in float32 and $\approx 10^{-29}$ in float64 checks for \texttt{FlipGCNN}).

Models train for $60$ epochs on full $50\mathrm{k}$ CIFAR-10 or CIFAR-100 \citep{krizhevsky2009learning}, and for $300$ epochs on $5\mathrm{k}$ class-balanced CIFAR-10 (the first $500$ training images of each class, the same subset for every seed, giving half the image passes of a $60$-epoch $50\mathrm{k}$ run), using AdamW \citep{loshchilov2019decoupled} ($\mathrm{lr}=10^{-3}$, wd $0.05$, batch $128$, linear warmup + cosine decay, $\lambda_e = 1.0$, $T_{\mathrm{ramp}} = 0.3 T$). For discrete shift runs, the pair loss samples uniformly from the $8$ one-cell ($4$-pixel) circular shifts (\texttt{ONE\_CELL\_SHIFTS}), shift augmentation applies one shared shift per minibatch, and under the zero-fill control (\texttt{--shift-fill zero}) augmentation uses zero-filling while the pair loss retains circular wrap (isolating the augmentation seam confound). Passing both $x$ and $g\cdot x$ on the full batch incurs $\approx 2\times$ training FLOPs vs.\ \texttt{none}/\texttt{aug} (H100 median wall-clock $1.17\times$--$1.18\times$ on Tier~1, $1.82\times$--$1.85\times$ on Tier~2), compared with SER's sub-batched $\approx 1.008\times$ FLOPs \citep{lee2026ser}. To isolate the loss form cleanly, our SER baseline places SER's 2-layer $512$-d GELU projector and symmetric patch-wise NT-Xent ($\lambda_e = 0.5$, $\tau = 0.3$, $16$ tokens/image, inter-image negatives) directly at our attachment point $\Phi$ with our $30\%$ ramp and supervised $\Lce$ (differing from the full self-supervised SER framework, which attaches at an intermediate block on a sub-batch without ramping). We compare four arms: \texttt{none}, \texttt{aug}, \texttt{equi} ($\Lce$ on first view only + $\Lequi$), and \texttt{augequi}. All Tier-1 metrics use the full $10\mathrm{k}$ test set ($\LEE$ uses its first $2{,}000$ images).

\subsection{Tier 2: Pretrained $224\times 224$ Benchmark and Interventions}

We fine-tune five ImageNet-1k \texttt{timm} backbones with a shared \texttt{GAP $\to$ LayerNorm $\to$ Linear} head: \textbf{ResNet-50} ($23.7\mathrm{M}$, $7\times 7$, \citealp{he2016deep,wightman2021resnet}), \textbf{ViT-S/16} ($21.7\mathrm{M}$, $14\times 14$, \citealp{dosovitskiy2021image,steiner2022how}), serial hybrid \textbf{CoAtNet-0} ($26.7\mathrm{M}$, $7\times 7$, \citealp{dai2021coatnet}), interleaved hybrid \textbf{MaxViT-T} ($30.2\mathrm{M}$, $7\times 7$, \citealp{tu2022maxvit}), and \textbf{Parallel Hybrid} ($37.9\mathrm{M}$), a decoupled late-fusion parallel CNN--ViT design that contrasts with Conformer \citep{peng2021conformer} and Mobile-Former \citep{chen2022mobileformer} (which couple streams in every block and are pretrained jointly from scratch) by joining off-the-shelf pretrained ResNet-50 \texttt{layer3} ($1024\times 14\times 14$) and ViT-S/16 patch tokens ($384\times 14\times 14$, retaining learned PEs), projected with LayerNorm to $384$, through a single bidirectional 6-head spatial cross-attention bridge and two standard zero-padded $3\times 3$ conv+GroupNorm($32,512$) layers. Because the Tier-2 fusion convs use standard zero padding (\texttt{padding=1}) matching pretrained convention, Parallel Hybrid carries noticeable boundary fixed-pattern energy even without equivariance loss ($\FixFrac \in [0.28, 0.60]$ across datasets, cf.\ \citealp{islam2020much}).

We test two true-$D_4$ datasets, \textbf{EuroSAT} ($10$ classes, \citealp{helber2019eurosat}) and \textbf{PCam} ($2$ classes, \citealp{veeling2018rotation}), and two misspecified-$D_4$ natural upright datasets, \textbf{CIFAR-100} ($100$ classes) and \textbf{Oxford-IIIT Pets} ($37$ classes, \citealp{parkhi2012cats}), at nested class-balanced subsets $f \in \{0.01, 0.1, 1.0\}$. EuroSAT has no official test split, so we hold out a fixed stratified $20\%$ of each class, whereas the other three datasets use their official test sets. Accuracy is computed on the full test set, equivariance defects, prediction agreement, and rotated-view accuracies use a fixed random subset of $5{,}000$ test images (all of them when the test set is smaller), and $\LEE$ uses the first $1{,}000$ of these. Crucially, $f = 0.01$ corresponds to very different sample densities across datasets: $1$ image/class on Pets ($n=37$) and $5$ images/class on CIFAR-100 ($n=500$), versus $21.6$ images/class on EuroSAT ($n=216$) and $1{,}311$ images/class on PCam ($n=2{,}622$). All runs train for a fixed budget of $2{,}000$ steps without early stopping (\texttt{val\_n=0}, batch $64$, which concatenates shuffled epochs on $1\%$ Pets so images repeat within each minibatch, with symmetry-free \texttt{RandomResizedCrop} min scale $0.5$ applied after a one-time $224\times 224$ resize/center-crop cache on Pets, AdamW wd $0.05$, $5\%$ warmup + cosine decay, grad clip $1.0$, $30\%$ ramp, bf16 AMP, $\eta_{\mathrm{pre}} = 5\times 10^{-5}$, and $\eta_{\mathrm{new}} = 5\times 10^{-4}$). Note two implementation details: first, because \texttt{equi} and \texttt{augequi} forward $[x;\, g\cdot x]$ as a single concatenated batch of size $128$, BatchNorm layers (in ResNet-50, CoAtNet-0, MaxViT-T, and Parallel Hybrid's ResNet branch) mix clean and transformed batch statistics and update running buffers with transformed views even under clean-view \texttt{equi}. Second, held-out accuracy and discrete equivariance defects run forward passes under bf16 AMP with fp32 accumulation, whereas continuous Lie-derivative $\LEE$ runs strictly in fp32 with TF32 disabled. On the exact same $f=0.01$ splits and seeds, we run three targeted interventions: \texttt{t2\_flip} (\texttt{hflip} only on Pets and CIFAR-100), $\lambda_e \in \{0.1, 0.3\}$ on the \texttt{equi} arm, and \texttt{t2\_phi\_both} ($\lambda_e=1$ on \texttt{fused} plus $\lambda_e=1$ on each branch) contrasted with matched-total-weight \texttt{t2\_le3\_ours} ($\lambda_e=3$ on \texttt{fused}).

% ============================================================================
% SECTION 5: TIER 1 RESULTS
% ============================================================================
\section{Tier 1 Results: Normalizer Exploits, Attachment Geometry, and Shift Transfer}
\label{sec:tier1}

\subsection{Normalizer Exploits and Closure by $\Lequi^{\mathrm{channel}}$}
\label{sec:t1_hack}

\begin{figure}[tbp]
  \centering
  \includegraphics[width=\textwidth]{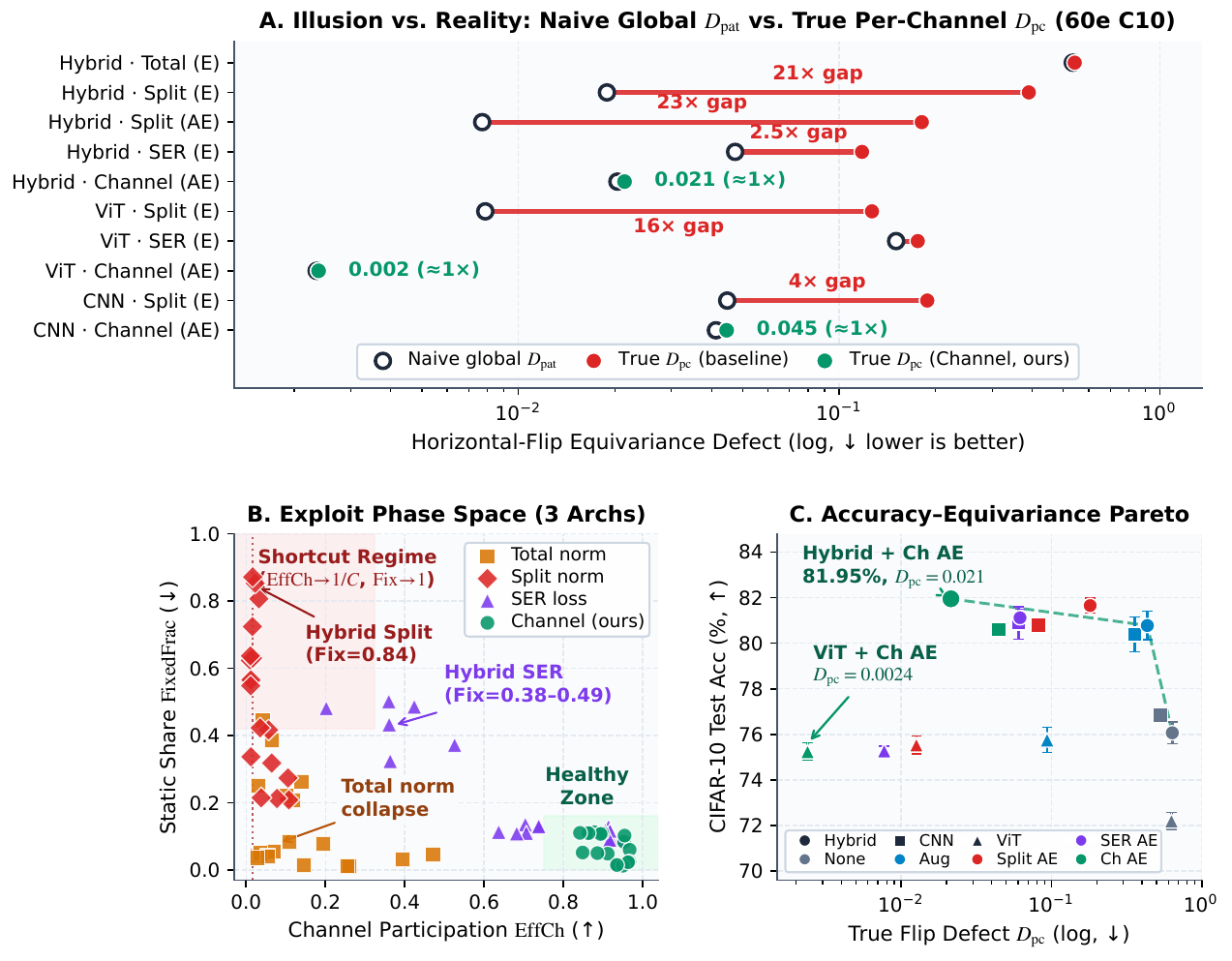}
  \caption{\textbf{Normalizer exploits and closure (Proposition~\ref{prop:hacking}, 60-epoch CIFAR-10 horizontal flip, 3 seeds).}
  \textbf{(A)} Naive global pattern defect $\Dpat$ (open) vs.\ true per-channel defect $\Dpc$ (filled): \texttt{split} understates $\Dpc$ by up to $23.5\times$ on Parallel Hybrid and $16\times$ on ViT, whereas $\Lequi^{\mathrm{channel}}$ aligns $\Dpat \approx \Dpc$.
  \textbf{(B)} Exploit phase space $(\EffCh, \FixFrac)$: \texttt{split} collapses into the rank-1 static-carrier corner ($\EffCh \to 1/C$, $\FixFrac \to 0.84$). Meanwhile, \texttt{total} collapses $\EffCh$ (with low $\FixFrac$ on ViT/Hybrid and elevated $\FixFrac$ on CNN), Hybrid \texttt{SER} retains substantial static energy, and only $\Lequi^{\mathrm{channel}}$ stays in the healthy corner.
  \textbf{(C)} Accuracy--equivariance Pareto frontier on CIFAR-10.}
  \label{fig:fig1}
\end{figure}

Figure~\ref{fig:fig1} and Table~\ref{tab:t1_norm} compare \texttt{total}, \texttt{split}, \texttt{ser}, and \texttt{channel} on 60-epoch CIFAR-10 horizontal flip across all three architectures.

\begin{table}[tbp]
\centering
\caption{Tier-1 60-epoch CIFAR-10 horizontal-flip loss comparison (3-seed mean $\pm$ std). Abbreviations: Eq = \texttt{equi}, AE = \texttt{augequi}, tot = \texttt{total}, spl = \texttt{split}, ch = \texttt{channel}, Ratio = $\Dpc/\Dpat$, $\Dpc^{\mathrm{s4}}$ = untrained $4$-px shift defect. Best per-architecture accuracy, $\Dpc$, $\EffCh$, $\Agr$, and $\Dpc^{\mathrm{s4}}$ in \textbf{bold} (SmallCNN's $\Dpc^{\mathrm{s4}}$ is exactly $0$ in every arm).}
\label{tab:t1_norm}
\footnotesize
\setlength{\tabcolsep}{3.2pt}
\renewcommand{\arraystretch}{0.96}
\begin{tabular}{@{}llcccccccc@{}}
\toprule
\textbf{Arch} & \textbf{Method} & \textbf{Acc (\%)} & $\Dpat$ & $\Dpc$ & \textbf{Ratio} & $\EffCh$ & $\FixFrac$ & $\Agr$ & $\Dpc^{\mathrm{s4}}$ \\
\midrule
\multirow{8}{*}{CNN}
 & None       & $76.84 \pm 0.25$ & 0.4739 & 0.5314 & 1.1$\times$ & 0.756 & 0.082 & 78.3 & 0.0000 \\
 & Aug        & $80.38 \pm 0.76$ & 0.3096 & 0.3581 & 1.2$\times$ & 0.738 & 0.102 & 85.5 & 0.0000 \\
 & Eq (tot)   & $78.73 \pm 0.67$ & 0.0518 & 0.2229 & 4.3$\times$ & 0.046 & 0.360 & 84.2 & 0.0000 \\
 & Eq (spl)   & $78.97 \pm 0.86$ & 0.0448 & 0.1882 & 4.2$\times$ & 0.044 & 0.352 & 85.8 & 0.0000 \\
 & Eq (SER)   & $78.33 \pm 0.11$ & 0.2262 & 0.2134 & 0.9$\times$ & 0.675 & 0.111 & 83.5 & 0.0000 \\
 & AE (SER)   & $\mathbf{80.89 \pm 0.71}$ & 0.0635 & 0.0604 & 1.0$\times$ & 0.727 & 0.131 & 92.0 & 0.0000 \\
 & Eq (ch)    & $79.20 \pm 0.74$ & 0.0689 & 0.0705 & 1.0$\times$ & 0.865 & 0.110 & 88.2 & 0.0000 \\
 & AE (ch)    & $80.59 \pm 0.19$ & 0.0413 & \textbf{0.0446} & 1.1$\times$ & \textbf{0.880} & 0.111 & \textbf{92.7} & 0.0000 \\
\midrule
\multirow{8}{*}{ViT}
 & None       & $72.20 \pm 0.37$ & 0.5932 & 0.6289 & 1.1$\times$ & 0.908 & 0.054 & 74.5 & 0.3285 \\
 & Aug        & $\mathbf{75.75 \pm 0.55}$ & 0.0892 & 0.0935 & 1.0$\times$ & 0.911 & 0.041 & 92.2 & 0.2507 \\
 & Eq (tot)   & $74.43 \pm 0.23$ & 0.3788 & 0.3107 & 0.8$\times$ & 0.031 & 0.043 & 82.5 & 0.2707 \\
 & Eq (spl)   & $74.93 \pm 0.69$ & 0.0079 & 0.1265 & 16.0$\times$ & 0.011 & 0.532 & 87.5 & 0.2471 \\
 & Eq (SER)   & $74.19 \pm 0.47$ & 0.1505 & 0.1758 & 1.2$\times$ & 0.912 & 0.121 & 86.3 & 0.1813 \\
 & AE (SER)   & $75.28 \pm 0.21$ & 0.0069 & 0.0077 & 1.1$\times$ & 0.926 & 0.090 & 98.0 & 0.1969 \\
 & Eq (ch)    & $74.30 \pm 0.53$ & 0.0078 & 0.0077 & 1.0$\times$ & 0.941 & 0.014 & 94.8 & \textbf{0.0666} \\
 & AE (ch)    & $75.25 \pm 0.37$ & 0.0023 & \textbf{0.0024} & 1.0$\times$ & \textbf{0.966} & 0.024 & \textbf{98.4} & 0.1251 \\
\midrule
\multirow{9}{*}{Hybrid}
 & None       & $76.07 \pm 0.47$ & 0.6062 & 0.6370 & 1.1$\times$ & 0.706 & 0.031 & 75.2 & 0.1884 \\
 & Aug        & $80.77 \pm 0.63$ & 0.4087 & 0.4346 & 1.1$\times$ & 0.790 & 0.045 & 83.0 & 0.1634 \\
 & Eq (tot)   & $79.53 \pm 0.73$ & 0.5350 & 0.5424 & 1.0$\times$ & 0.220 & 0.013 & 81.4 & 0.2110 \\
 & Eq (spl)   & $79.15 \pm 0.76$ & 0.0189 & 0.3902 & 20.6$\times$ & 0.032 & 0.558 & 83.1 & 0.1986 \\
 & AE (spl)   & $81.65 \pm 0.33$ & 0.0077 & 0.1809 & 23.5$\times$ & 0.024 & 0.844 & 88.6 & 0.2011 \\
 & Eq (SER)   & $79.56 \pm 0.24$ & 0.0474 & 0.1178 & 2.5$\times$ & 0.329 & 0.490 & 84.6 & 0.0996 \\
 & AE (SER)   & $81.12 \pm 0.37$ & 0.0329 & 0.0618 & 1.9$\times$ & 0.417 & 0.376 & \textbf{91.5} & 0.1561 \\
 & Eq (ch)    & $79.82 \pm 0.55$ & 0.0490 & 0.0504 & 1.0$\times$ & 0.882 & 0.051 & 86.3 & \textbf{0.0339} \\
 & AE (ch)    & $\mathbf{81.95 \pm 0.26}$ & 0.0204 & \textbf{0.0214} & 1.0$\times$ & \textbf{0.958} & 0.082 & 91.0 & 0.0396 \\
\bottomrule
\end{tabular}
\end{table}

The data cleanly separates the two variance-normalizer loopholes of Proposition~\ref{prop:hacking}. Under \texttt{total}, variance piles into a few channels ($\EffCh = 0.031$--$0.046$ on ViT and CNN with \texttt{equi}). On ViT and Hybrid, spatial maps flatten sharply ($\SpFrac$ drops $15.7\times$ on ViT and $5.2\times$ on Hybrid) without static templates ($\FixFrac \le 0.043$), whereas CNN \texttt{total} preserves spatial energy ($\SpFrac = 0.891$) while accumulating both channel dominance and static energy ($\FixFrac = 0.360$, $\Dpc/\Dpat = 4.3\times$). Under \texttt{split}, splitting the denominator blocks spatial flattening but systematically triggers single-channel static carrier injection: on Parallel Hybrid \texttt{augequi\_split}, $\FixFrac$ reaches $0.844$ and $\EffCh$ collapses to $0.024$ (near $1/64 = 0.0156$), creating a $23.5\times$ understatement between $\Dpat$ and $\Dpc$ (with $16.0\times$ understatement on ViT and $4.2\times$ on CNN).

Compared against SER's loss placed at $\Phi$ \citep{lee2026ser} (published $\lambda=0.5$ vs.\ our $\lambda=1.0$), SER avoids rank-1 collapse on CNN and ViT and slightly edges $\Lequi^{\mathrm{channel}}$ in accuracy under \texttt{augequi} on CNN ($80.89\%$ vs.\ $80.59\%$) while tying on ViT ($75.28\%$ vs.\ $75.25\%$). However, $\Lequi^{\mathrm{channel}}$ attains lower flip $\Dpc$ on every architecture under both \texttt{equi} ($2.3\times$--$23\times$ lower) and \texttt{augequi} ($1.35\times$--$3.2\times$ lower), eliminates SER's static-energy buildup on Parallel Hybrid ($\FixFrac = 0.051$--$0.082$ vs.\ $0.376$--$0.490$, $\EffCh = 0.882$--$0.958$ vs.\ $0.329$--$0.417$), and beats SER by $+0.83$\,pp on Parallel Hybrid \texttt{augequi} ($81.95\%$ vs.\ $81.12\%$). On discrete shift the two losses split: SER obtains lower shift defect on Parallel Hybrid ($0.00059$ vs.\ $0.00287$ under \texttt{equi}), whereas $\Lequi^{\mathrm{channel}}$ obtains lower shift defect on ViT ($0.0202$ vs.\ $0.1003$). Across all architectures and arms, $\Lequi^{\mathrm{channel}}$ closes both variance-normalizer loopholes ($\EffCh \in [0.87, 0.97]$, $\FixFrac \le 0.11$, $\Dpc/\Dpat \in [0.98, 1.08]$) and reduces untrained shift defect as a side effect. Consistent with Proposition~\ref{prop:hacking}(c), live denominators yield $\mathrm{VarRatio} > 1$ ($1.3\times$--$2.0\times$ on CNN, $3.9\times$--$5.9\times$ on ViT, and $53\times$--$67\times$ on Tier-1 Parallel Hybrid), whereas enabling stop-gradient denominators (\texttt{--detach-norm --ramp 0}) triggered spatial-variance collapse on toy and small synthetic test runs.

\subsection{Hard Constraints, Early Mirror Pairing, and the Regular-Rep G-CNN Control}
\label{sec:t1_hard}

\begin{figure}[tbp]
  \centering
  \includegraphics[width=\textwidth]{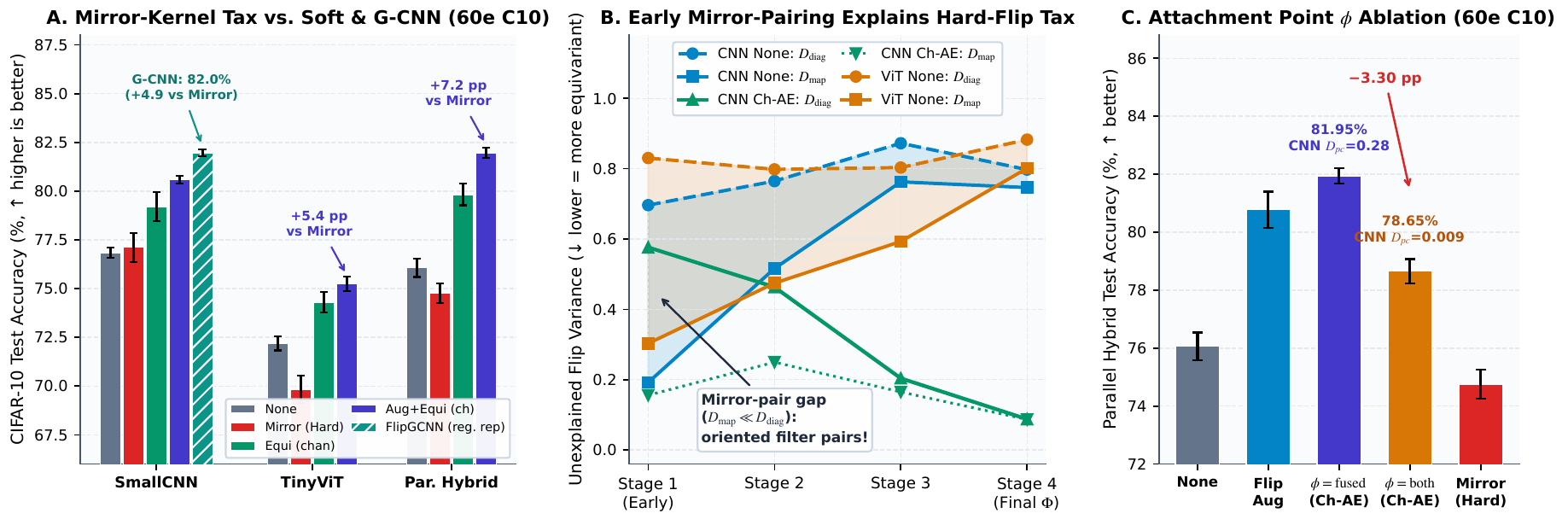}
  \caption{\textbf{Trivial hard-flip tax, early mirror pairing, and attachment point (60-epoch CIFAR-10, 3 seeds).}
  \textbf{(A)} Trivial \texttt{MirrorKernel} constraints trail late-stage $\Lequi^{\mathrm{channel}}$ across all three architectures, whereas parameter-matched regular-representation \texttt{FlipGCNN} ($343\mathrm{k}$, hatched) eliminates the tax completely ($81.97\%$).
  \textbf{(B)} Early layers exhibit $\Dmap \ll \Ddiag$ (mirror-paired filters), preserved by late-stage $\Lequi^{\mathrm{channel}}$.
  \textbf{(C)} Attaching $\Lequi^{\mathrm{channel}}$ to the hybrid's branches ($\phi=\mathrm{both}$) lowers accuracy by $3.30$\,pp relative to late attachment ($\phi=\mathrm{fused}$).}
  \label{fig:fig2}
\end{figure}

Figure~\ref{fig:fig2} tests Remark~\ref{rem:bandwidth}. Enforcing trivial layerwise flip equivariance (\texttt{hardflip}) achieves $\Dpc^{\mathrm{flip}} = 0$ but trails late-stage $\Lequi^{\mathrm{channel}}$ (\texttt{augequi}) by $3.5$--$7.2$\,pp on CIFAR-10 ($50\mathrm{k}$), with the same penalty persisting at $5\mathrm{k}$ labels ($300$ epochs) and under \texttt{RandomCrop} (Appendix Tables~\ref{tab:t1_hard_boundary} and~\ref{tab:t1_regimes}). Panel~B shows why: unregularized early layers spontaneously form channel-permuting mirror pairs ($\Dmap \ll \Ddiag$ at \texttt{conv1} and \texttt{block1}). Late-stage $\Lequi^{\mathrm{channel}}$ leaves these early mirror pairs intact while converging smoothly to trivial equivariance at \texttt{conv4}. Conversely, forcing $\Lequi^{\mathrm{channel}}$ onto the hybrid's branches ($\phi=\mathrm{both}$, Panel~C) drives \texttt{cnn\_branch} defect from $0.281$ down to $0.009$ and immediately costs $3.30$\,pp ($81.95\% \to 78.65\%$).

The matched-parameter regular-representation \texttt{FlipGCNN} ($343\mathrm{k}$ params, exact flip and shift equivariance) completes the picture: preserving unconstrained filters in orientation pairs beats \texttt{MirrorKernel} by $4.2$--$6.2$\,pp and beats soft-regularized SmallCNN by $1.4$--$2.6$\,pp across $50\mathrm{k}$ ($81.97\%$), $5\mathrm{k}$ ($62.77\%$, $300$ epochs), and \texttt{RandomCrop} ($85.54\%$, Appendix Tables~\ref{tab:t1_hard_boundary}--\ref{tab:t1_regimes}). Thus, for a CNN trained from scratch under a known exact symmetry, a regular-representation G-CNN remains the strongest choice, while soft $\Lequi^{\mathrm{channel}}$ is the drop-in alternative for arbitrary pretrained, Transformer, and hybrid architectures and for imperfect or uncertain symmetries.

\subsection{CNN-to-Hybrid Shift Transfer and Boundary Controls}
\label{sec:t1_shift}

\begin{figure}[tbp]
  \centering
  \includegraphics[width=\textwidth]{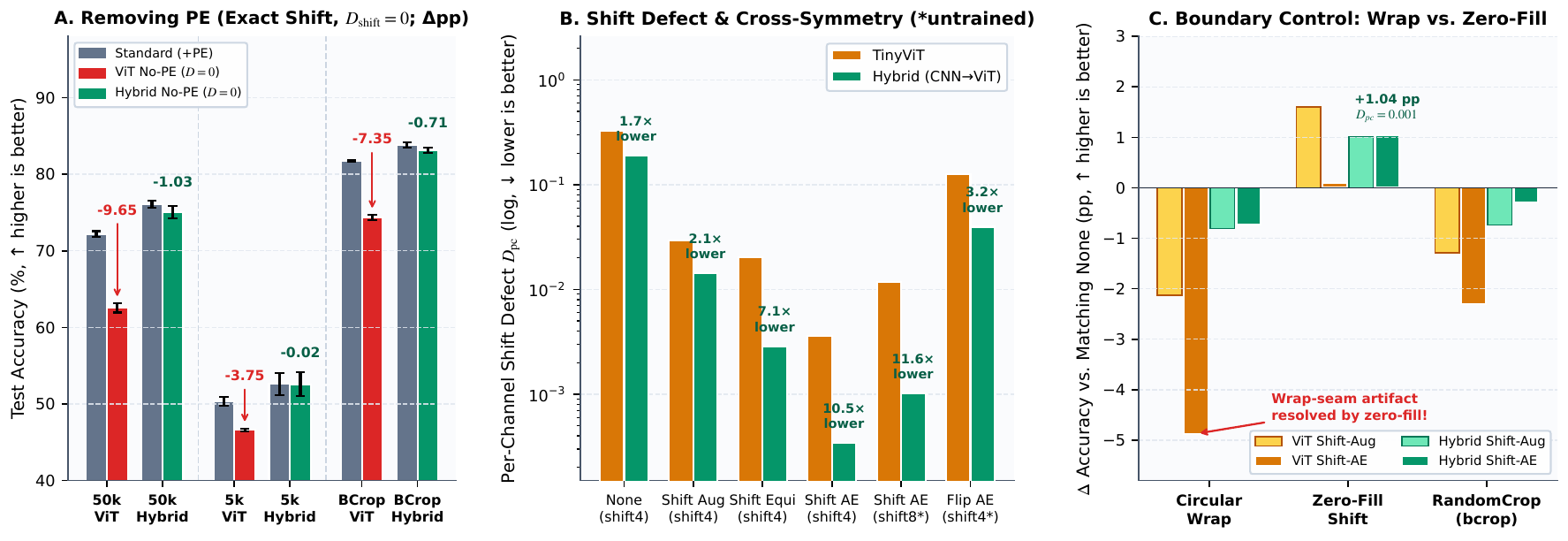}
  \caption{\textbf{PE-free shift transfer (Proposition~\ref{prop:hybrid_shift}) and boundary control (3 seeds).}
  \textbf{(A)} Dropping PE (\texttt{hardshift}) degrades standalone ViT severely across $50\mathrm{k}$, $5\mathrm{k}$, and \texttt{RandomCrop}, whereas Parallel Hybrid loses at most $1.03$\,pp.
  \textbf{(B)} With PE retained, Parallel Hybrid achieves $1.7\times$--$11.6\times$ lower shift defect than ViT across trained and untrained shifts.
  \textbf{(C)} Zero-fill shift augmentation (\texttt{zfill}) eliminates the circular-wrap seam penalty on ViT.}
  \label{fig:fig3}
\end{figure}

Figure~\ref{fig:fig3} tests Proposition~\ref{prop:hybrid_shift}. Removing positional embeddings (\texttt{hardshift}, exact $\Dpc^{\mathrm{shift4}} = 0$) drops standalone TinyViT by $-9.65$\,pp ($50\mathrm{k}$), $-3.75$\,pp ($5\mathrm{k}$), and $-7.35$\,pp under \texttt{RandomCrop}, whereas Parallel Hybrid loses only $-1.03$, $-0.02$, and $-0.71$\,pp (a $10.3\times$ smaller drop under \texttt{RandomCrop}, Panel~A). With learned PE retained (Panel~B), Parallel Hybrid attains $10.5\times$ lower trained shift defect and $11.6\times$ lower untrained $8$-pixel shift defect than TinyViT. Panel~C resolves a boundary confound: circular-wrap shift augmentation creates border seams that hurt ViT accuracy, whereas zero-filled shift augmentation (\texttt{zfill}) restores positive accuracy gains on both ViT ($73.80\%$ vs.\ $72.20\%$ \texttt{none}) and Parallel Hybrid ($77.08\%$ vs.\ $76.07\%$ \texttt{none}). Adding $\Lequi^{\mathrm{channel}}$ (\texttt{Shift AE}) cuts shift defect $27\times$ below \texttt{Shift Aug} on Parallel Hybrid at matched accuracy ($77.11\%$ vs.\ $77.08\%$) and $7.2\times$ on ViT at a $-1.51$\,pp trade-off ($72.29\%$ vs.\ $73.80\%$, Table~\ref{tab:t1_hard_boundary}).

\subsection{Tier-1 Multi-Regime Generality and Protocol Lessons}
\label{sec:t1_gen}

Across all five Tier-1 regimes (Figure~\ref{fig:fig8}A in Appendix~\ref{app:extra} and Appendix Table~\ref{tab:t1_regimes}), $\Lequi^{\mathrm{channel}}$ cuts flip defect by $5\times$--$246\times$ relative to flip augmentation (on $5\mathrm{k}$ CIFAR-10 at $300$ epochs, \texttt{Flip Aug} edges \texttt{Flip AE} by $0.14$--$0.68$\,pp in accuracy while \texttt{Flip AE} cuts $\Dpc^{\mathrm{flip}}$ by $24\times$--$246\times$). Two protocol findings are worth noting for future benchmarks. First, on uncropped $32\times 32$ CIFAR-100, training logs revealed severe overfitting in the higher-capacity models (Parallel Hybrid \texttt{none} hit $98.9\%$ train accuracy, peaked at epoch $22$, and dropped $5.43$\,pp to $34.4\%$). Adding standard \texttt{RandomCrop} (\texttt{c100\_bcrop}) eliminates this overfitting (post-peak drop $\le 0.10$\,pp), lifts Parallel Hybrid \texttt{none} to $50.95\%$, and allows Parallel Hybrid \texttt{flip augequi} to reach $53.17\%$ ($+1.18$\,pp over \texttt{flip aug} at $5.2\times$ lower flip defect). Second, adding \texttt{RandomCrop} on CIFAR-10 compresses flip-augmentation accuracy margins over \texttt{none} across all three architectures (e.g., Parallel Hybrid $+4.71 \to +1.53$\,pp and ViT $+3.56 \to -0.16$\,pp), though $\Lequi^{\mathrm{channel}}$ still reduces flip defect by $8\times$--$11\times$.

% ============================================================================
% SECTION 6: TIER 2 PRETRAINED RESULTS & INTERVENTIONS
% ============================================================================
\section{Tier 2 Results: Pretrained Scale, Buffering, and Causal Interventions}
\label{sec:tier2}

\subsection{The Symmetry Phase Diagram: True vs.\ Misspecified $D_4$}
\label{sec:t2_phase}

Figures~\ref{fig:fig5} and~\ref{fig:fig6} and Table~\ref{tab:t2_highlights} summarize the $720$-run pretrained $D_4$ grid across all five backbones. Four findings stand out:

\begin{figure}[tbp]
  \centering
  \includegraphics[width=\textwidth]{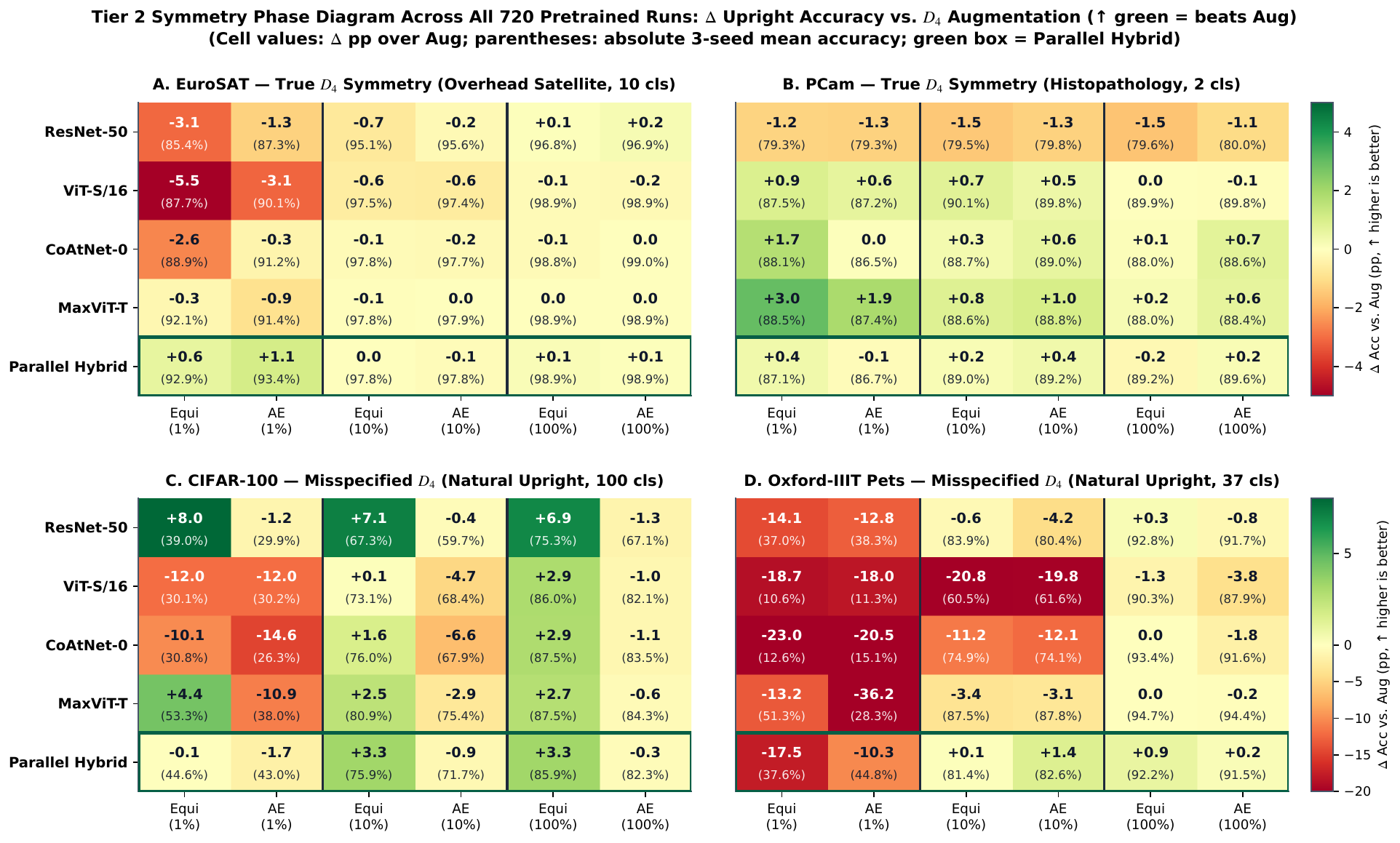}
  \caption{\textbf{Tier-2 symmetry phase diagram across the $720$-run pretrained $D_4$ grid ($224\times 224$, 3 seeds/cell).} Cells show $\Delta\mathrm{Acc}$ (pp) vs.\ $D_4$ augmentation (\texttt{aug}), with absolute 3-seed accuracy in parentheses. \textbf{(A--B)} True $D_4$ (EuroSAT, PCam): $\Lequi^{\mathrm{channel}}$ stays within $0.6$\,pp of \texttt{aug} or beats it across non-ResNet backbones at $10\%$--$100\%$, and Parallel Hybrid gains at $1\%$ on PCam and EuroSAT. \textbf{(C--D)} Misspecified $D_4$ (CIFAR-100, Pets): $1\%$-label fine-tuning degrades monolithic backbones sharply, whereas Parallel Hybrid (green box) retains higher accuracy under \texttt{augequi}. At $10\%$--$100\%$ on CIFAR-100, clean-view \texttt{equi} outperforms \texttt{aug} on every backbone.}
  \label{fig:fig5}
\end{figure}

\begin{figure}[tbp]
  \centering
  \includegraphics[width=\textwidth]{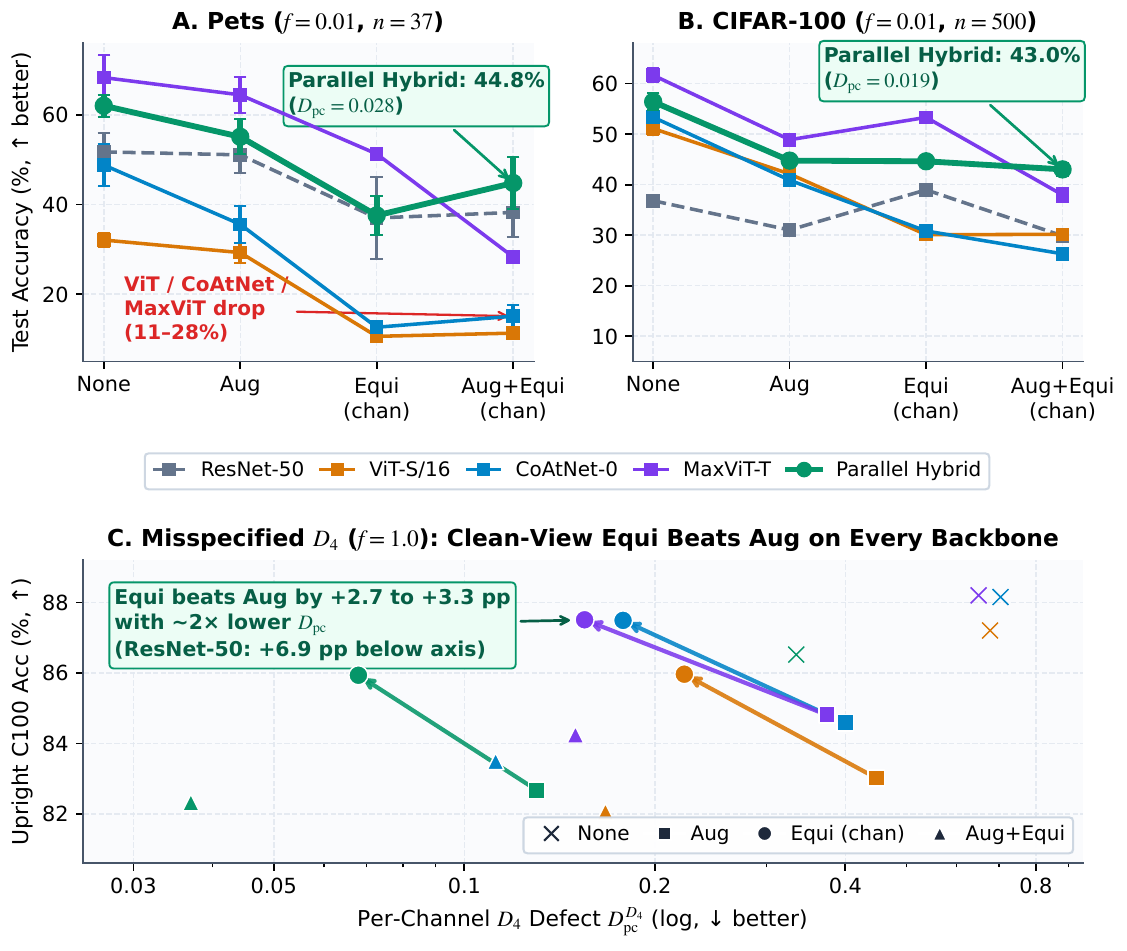}
  \caption{\textbf{Low-data retention under misspecified $D_4$ and full-data \texttt{equi} vs.\ \texttt{aug} trade-off.}
  \textbf{(A--B)} At $f=0.01$ (Pets $1$/cls, CIFAR-100 $5$/cls), Parallel Hybrid retains $72\%$ and $76\%$ of baseline accuracy under \texttt{augequi} vs.\ $31\%$--$41\%$ and $49\%$--$62\%$ for ViT-S/16, CoAtNet-0, and MaxViT-T (ResNet-50 retains a larger share from lower baselines because the loss binds far less on it).
  \textbf{(C)} On full CIFAR-100 ($f=1.0$), clean-view \texttt{equi} outperforms \texttt{aug} on every backbone at about $2\times$ lower defect, while still trailing \texttt{none} by $0.6$--$1.2$\,pp (ResNet-50, $+6.9$\,pp at $68.4\% \to 75.3\%$, falls below the plotted accuracy window).}
  \label{fig:fig6}
\end{figure}

\begin{enumerate}[leftmargin=1.5em,itemsep=3pt]
  \item \textbf{Feature-level defect gap (augmentation vs.\ loss):} Consistent with \citet{bruintjes2023what} and \citet{moskalev2023genuine}, $D_4$ augmentation does lower feature-level defect, cutting held-out $\Dpc^{D_4}$ relative to \texttt{none} by a median of $18.6\%$ across the $720$-run grid ($11.2\%$ EuroSAT, $12.5\%$ PCam, $34.7\%$ Pets, $41.5\%$ CIFAR-100). Explicit $\Lequi^{\mathrm{channel}}$ cuts held-out $\Dpc^{D_4}$ by a median of $93.7\%$ (\texttt{equi}) to $96.0\%$ (\texttt{augequi}).
  \item \textbf{True-$D_4$ histopathology (PCam) and overhead imagery (EuroSAT):} On PCam at $f=0.01$, \texttt{equi} beats both \texttt{none} and \texttt{aug} on all three seeds for MaxViT-T (paired $+2.98 \pm 1.03$\,pp over \texttt{aug}) and CoAtNet-0 ($+1.69 \pm 0.92$\,pp), improves the 3-seed mean on ViT-S/16 (paired $+0.94 \pm 1.91$\,pp, winning $2/3$ seeds), and ties \texttt{none} on Parallel Hybrid ($87.12\%$ vs.\ $87.14\%$, above \texttt{aug}'s $86.76\%$). At $f=0.1$, \texttt{equi}/\texttt{augequi} beats \texttt{aug} across all four non-ResNet backbones (led by ViT-S/16 at $90.08\%$) at roughly $20\times$ lower defect. On EuroSAT $f=0.01$, Parallel Hybrid is the only backbone where both \texttt{equi} and \texttt{augequi} ($93.40\%$) beat both \texttt{none} and \texttt{aug}. Standalone ResNet-50 trails the attention and hybrid backbones in every regime except $1\%$ Pets, where it beats ViT-S/16 and CoAtNet-0 under every arm (Table~\ref{tab:t2_highlights}).
  \item \textbf{Low-data $D_4$ collapse and baseline-relative retention:} On $1\%$ Pets ($n=37$, $1$ image/class) and $1\%$ CIFAR-100 ($n=500$, $5$ images/class), training logs show that all non-ResNet backbones reach $100\%$ training accuracy ($\Lce \approx 0.000$--$0.001$) by step $400$--$600$ and cut held-out $\Dpc^{D_4}$ by $95\%$--$99.8\%$, yet monolithic test accuracy plunges under \texttt{augequi} (Figure~\ref{fig:fig6}A--B). In baseline-relative terms ($\mathrm{Acc}_{\mathrm{arm}}/\mathrm{Acc}_{\mathrm{none}}$), Parallel Hybrid under \texttt{augequi} retains $72\%$ of baseline on Pets ($44.8\%$ vs.\ $62.1\%$) and $76\%$ on CIFAR-100 ($43.0\%$ vs.\ $56.4\%$), compared with $31\%$--$41\%$ on Pets and $49\%$--$62\%$ on CIFAR-100 for ViT-S/16, CoAtNet-0, and MaxViT-T. Unlike CoAtNet-0 and MaxViT-T, whose hybrid backbones are pretrained end to end, Parallel Hybrid's fusion bridge is randomly initialized and trained only during these $2{,}000$ steps, so the module that absorbs the constraint is learned from as few as $37$ training images. ResNet-50 retains a slightly larger fraction ($74\%$ and $81\%$), but from lower baselines ($51.8\%$, $36.8\%$) and because the loss binds far less on it: its \texttt{augequi} $\Dpc^{D_4}$ stays at $0.64$ (Pets) and $0.13$ (CIFAR-100), versus $0.028$ and $0.019$ for Parallel Hybrid. Under \texttt{equi} alone at $\lambda_e=1.0$, MaxViT-T drops less ($-17.0$\,pp Pets, $-8.3$\,pp C100) than Parallel Hybrid ($-24.5$\,pp, $-11.8$\,pp). Note also the sample-density confound: Pets and CIFAR-100 have $1$ and $5$ images/class at $f=0.01$, compared with $21.6$ on EuroSAT and $1{,}311$ on PCam.
  \item \textbf{Full-data misspecified symmetry (Figure~\ref{fig:fig6}C):} On full CIFAR-100 ($f=1.0$), clean-view \texttt{equi} keeps $\Lce$ strictly on upright images and beats $D_4$ \texttt{aug} on every backbone by $+2.7$ to $+6.9$\,pp at about $2\times$ ($1.9\times$--$2.4\times$) lower $\Dpc^{D_4}$ (while lifting Parallel Hybrid's unseen $45^\circ$ accuracy to $73.6\%$). Crucially, however, \texttt{equi} still trails plain \texttt{none} fine-tuning by $0.6$--$1.2$\,pp on every backbone, confirming that a false symmetry still carries a small upright-accuracy cost even at full data.
\end{enumerate}

\begin{table}[tbp]
\centering
\caption{Tier-2 pretrained $224\times 224$ results across all five backbones on true-$D_4$ (EuroSAT, PCam) and misspecified-$D_4$ (Pets, CIFAR-100) regimes (3-seed mean $\pm$ std accuracy in \%, with complete 720-run tables in the accompanying code and data repository). Here $r_{45}$ denotes unseen $45^\circ$ accuracy (\%), and $\Dpc$ denotes per-channel $D_4$ defect. \textbf{Bold} indicates the best accuracy in each column within a regime (both entries when tied at the displayed precision).}
\label{tab:t2_highlights}
\scriptsize
\setlength{\tabcolsep}{2.2pt}
\renewcommand{\arraystretch}{0.95}
\begin{tabular}{@{}llcccccccc@{}}
\toprule
 & & \multicolumn{2}{c}{\textbf{None}} & \multicolumn{2}{c}{\textbf{Aug ($D_4$)}} & \multicolumn{2}{c}{\textbf{Equi (ch)}} & \multicolumn{2}{c}{\textbf{Aug+Equi (ch)}} \\
\cmidrule(lr){3-4}\cmidrule(lr){5-6}\cmidrule(lr){7-8}\cmidrule(lr){9-10}
\textbf{Regime} & \textbf{Backbone} & \textbf{Acc} & $\Dpc$ & \textbf{Acc} & $\Dpc$ & \textbf{Acc ($r_{45}$)} & $\Dpc$ & \textbf{Acc ($r_{45}$)} & $\Dpc$ \\
\midrule
\multirow{5}{*}{\shortstack[l]{EuroSAT\\ $1\%$ (22/c)}}
 & ResNet-50 & $86.0\pm0.7$ & .877 & $88.5\pm1.2$ & .863 & $85.4\pm0.9$ (73) & .093 & $87.3\pm1.0$ (75) & .064 \\
 & ViT-S/16  & $\mathbf{92.7\pm1.1}$ & .628 & $\mathbf{93.2\pm1.5}$ & .524 & $87.7\pm1.2$ (86) & .010 & $90.1\pm1.4$ (88) & .002 \\
 & CoAtNet-0 & $91.5\pm1.5$ & .454 & $91.5\pm2.0$ & .347 & $88.9\pm1.5$ (87) & .011 & $91.2\pm2.2$ (90) & .001 \\
 & MaxViT-T  & $91.8\pm0.5$ & .645 & $92.3\pm0.8$ & .582 & $92.1\pm1.2$ (87) & .006 & $91.4\pm1.6$ (88) & .003 \\
 & Par.\ Hyb. & $92.2\pm1.5$ & .109 & $92.3\pm2.2$ & .092 & $\mathbf{92.9\pm0.9}$ (92) & .013 & $\mathbf{93.4\pm1.3}$ (92) & .012 \\
\midrule
\multirow{5}{*}{\shortstack[l]{PCam\\ $1\%$ (1311/c)}}
 & ResNet-50 & $79.7\pm1.1$ & .891 & $80.5\pm0.4$ & .894 & $79.3\pm1.2$ (72) & .192 & $79.3\pm1.0$ (75) & .164 \\
 & ViT-S/16  & $\mathbf{87.1\pm0.5}$ & .649 & $86.6\pm1.6$ & .527 & $87.5\pm0.3$ (87) & .032 & $87.2\pm0.3$ (87) & .020 \\
 & CoAtNet-0 & $86.3\pm0.9$ & .534 & $86.4\pm1.6$ & .412 & $88.1\pm1.1$ (88) & .034 & $86.5\pm0.6$ (87) & .010 \\
 & MaxViT-T  & $85.6\pm1.0$ & .621 & $85.5\pm1.1$ & .517 & $\mathbf{88.5\pm0.9}$ (87) & .028 & $\mathbf{87.4\pm0.4}$ (85) & .021 \\
 & Par.\ Hyb. & $\mathbf{87.1\pm0.6}$ & .415 & $\mathbf{86.8\pm1.1}$ & .381 & $87.1\pm0.2$ (87) & .075 & $86.7\pm0.2$ (86) & .040 \\
\midrule
\multirow{5}{*}{\shortstack[l]{PCam\\ $10\%$}}
 & ResNet-50 & $81.4\pm0.8$ & .892 & $81.0\pm0.5$ & .900 & $79.5\pm0.2$ (75) & .188 & $79.8\pm0.0$ (74) & .165 \\
 & ViT-S/16  & $87.2\pm0.3$ & .576 & $\mathbf{89.3\pm0.0}$ & .501 & $\mathbf{90.1\pm0.9}$ (90) & .028 & $\mathbf{89.8\pm0.5}$ (89) & .025 \\
 & CoAtNet-0 & $\mathbf{87.8\pm1.0}$ & .445 & $88.4\pm0.8$ & .350 & $88.7\pm0.3$ (88) & .024 & $89.0\pm0.8$ (89) & .018 \\
 & MaxViT-T  & $87.5\pm0.7$ & .538 & $87.8\pm0.8$ & .472 & $88.6\pm1.3$ (87) & .021 & $88.8\pm1.2$ (88) & .023 \\
 & Par.\ Hyb. & $87.6\pm0.8$ & .308 & $88.8\pm0.6$ & .267 & $89.0\pm0.2$ (88) & .021 & $89.2\pm0.5$ (89) & .014 \\
\midrule
\multirow{5}{*}{\shortstack[l]{Pets\\ $1\%$ (1/c)}}
 & ResNet-50 & $51.8\pm4.3$ & .928 & $51.1\pm4.0$ & 1.03 & $37.0\pm9.1$ (33) & .604 & $38.3\pm5.4$ (34) & .644 \\
 & ViT-S/16  & $32.1\pm1.6$ & .615 & $29.3\pm2.2$ & .414 & $10.6\pm1.0$ (10) & .024 & $11.3\pm0.5$ (11) & .003 \\
 & CoAtNet-0 & $48.8\pm4.7$ & .708 & $35.6\pm4.1$ & .496 & $12.6\pm0.6$ (12) & .082 & $15.1\pm2.5$ (15) & .002 \\
 & MaxViT-T  & $\mathbf{68.3\pm5.0}$ & .649 & $\mathbf{64.5\pm4.0}$ & .478 & $\mathbf{51.3\pm1.2}$ (49) & .079 & $28.3\pm1.0$ (30) & .005 \\
 & Par.\ Hyb. & $62.1\pm2.5$ & .870 & $55.1\pm3.9$ & .772 & $37.6\pm4.4$ (36) & .047 & $\mathbf{44.8\pm5.8}$ (44) & .028 \\
\midrule
\multirow{5}{*}{\shortstack[l]{C100\\ $100\%$}}
 & ResNet-50 & $76.1\pm0.2$ & .853 & $68.4\pm0.3$ & .845 & $75.3\pm0.2$ (23) & .358 & $67.1\pm0.8$ (22) & .290 \\
 & ViT-S/16  & $87.2\pm0.2$ & .677 & $83.0\pm0.2$ & .448 & $86.0\pm0.4$ (73) & .223 & $82.1\pm0.2$ (72) & .167 \\
 & CoAtNet-0 & $\mathbf{88.2\pm0.1}$ & .704 & $84.6\pm0.2$ & .400 & $\mathbf{87.5\pm0.2}$ (67) & .178 & $83.5\pm0.1$ (67) & .112 \\
 & MaxViT-T  & $\mathbf{88.2\pm0.2}$ & .650 & $\mathbf{84.8\pm0.2}$ & .374 & $\mathbf{87.5\pm0.2}$ (68) & .155 & $\mathbf{84.3\pm0.3}$ (67) & .150 \\
 & Par.\ Hyb. & $86.5\pm0.2$ & .335 & $82.7\pm0.1$ & .130 & $85.9\pm0.1$ (74) & .068 & $82.3\pm0.4$ (71) & .037 \\
\bottomrule
\end{tabular}
\end{table}

\subsection{One-Sided Modular Buffering Across Internal Stages}
\label{sec:t2_buffer}

\begin{figure}[tbp]
  \centering
  \includegraphics[width=\textwidth]{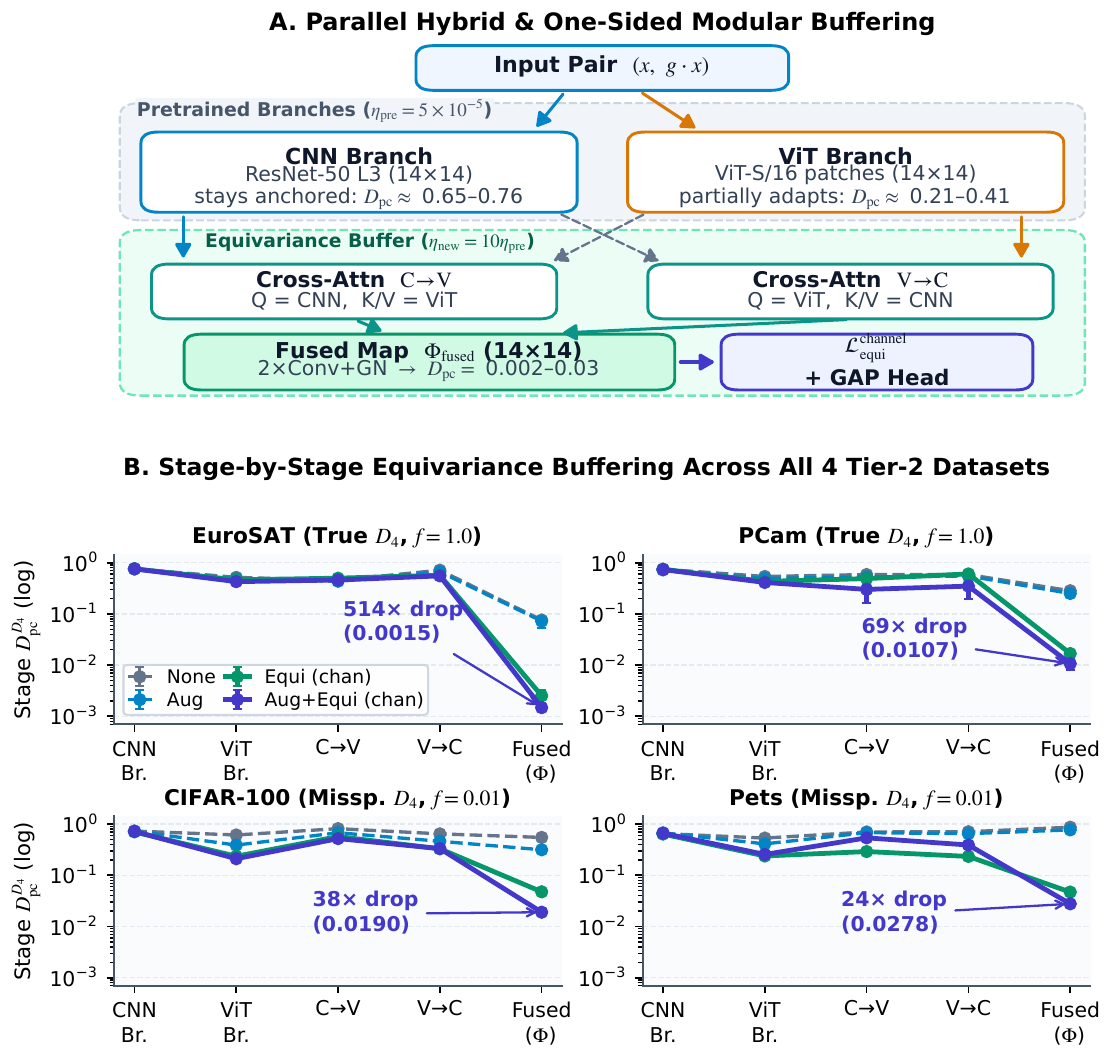}
  \caption{\textbf{One-sided modular buffering inside Parallel Hybrid.}
  \textbf{(A)} Pretrained ResNet-50 \texttt{layer3} stays anchored while ViT-S/16 partially adapts and the cross-attention + conv bridge absorbs the remaining constraint at $\Phi_{\mathrm{fused}}$.
  \textbf{(B)} Stage-by-stage $\Dpc^{D_4}$ across all four Tier-2 datasets ($f=1.0$ on EuroSAT/PCam, $f=0.01$ on CIFAR-100/Pets, 3-seed mean $\pm$ std), exhibiting a $24\times$--$514\times$ drop from \texttt{cnn\_branch} to $\Phi_{\mathrm{fused}}$.}
  \label{fig:fig4}
\end{figure}

Inspecting the five internal stages of Parallel Hybrid across all four datasets (Figure~\ref{fig:fig4}) shows that buffering is specifically \emph{one-sided}. The pretrained ResNet-50 \texttt{cnn\_branch} (\texttt{layer3}, $14\times 14$) moves by at most $0.02$ between \texttt{none} and \texttt{augequi} ($0.65$--$0.76$ across datasets). By contrast, \texttt{vit\_branch} visibly adapts ($0.61 \to 0.21$ on $1\%$ CIFAR-100, $0.53 \to 0.26$ on $1\%$ Pets, $0.54 \to 0.41$ on full PCam), and the cross-attention + convolutional fusion bridge absorbs the remaining constraint, producing a $24\times$--$514\times$ stage drop into $\Phi_{\mathrm{fused}}$. Because standalone ResNet-50 (\texttt{layer4}, $7\times 7$) drops from $0.85$--$0.89$ to $0.06$--$0.29$ under \texttt{augequi} on EuroSAT, PCam, and CIFAR-100 at every label fraction when regularized directly, a universal ResNet floor cannot explain why \texttt{cnn\_branch} stays at $0.65$--$0.76$. Section~\ref{sec:t2_causal} tests \texttt{layer3} directly.

\subsection{Causal Interventions at $1\%$ Labels: Attachment Point, True Flip, and $\lambda_e$ Sweep}
\label{sec:t2_causal}

\begin{figure}[tbp]
  \centering
  \includegraphics[width=\textwidth]{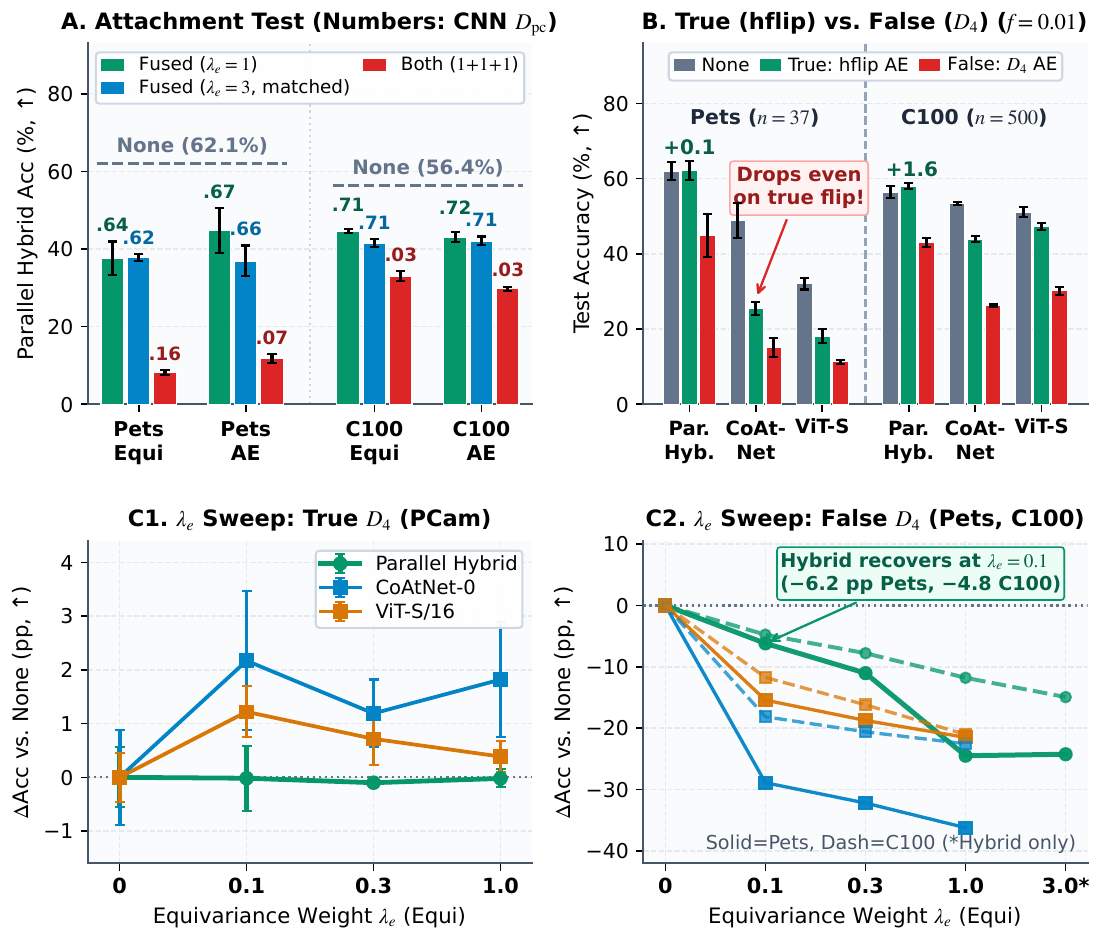}
  \caption{\textbf{Controlled $f=0.01$ Tier-2 interventions (3-seed mean $\pm$ std).}
  \textbf{(A) Attachment intervention (\texttt{t2\_phi\_both} vs.\ \texttt{t2\_le3\_ours}):} Keeping $\lambda_e=1$ or $\lambda_e=3$ on \texttt{fused} leaves \texttt{cnn\_branch} anchored ($0.62$--$0.72$, green/blue numbers) and stays within $8$\,pp of $\lambda_e=1$. Applying $\lambda_e=1$ on \texttt{fused} plus $\lambda_e=1$ on each branch drives both branches down (\texttt{cnn\_branch} $0.03$--$0.16$, red numbers) and collapses accuracy to monolithic levels.
  \textbf{(B) True (\texttt{hflip}) vs.\ false ($D_4$) symmetry (\texttt{t2\_flip}):} Monolithic CoAtNet-0 and ViT-S/16 still degrade sharply under true \texttt{hflip AE}, whereas Parallel Hybrid preserves Pets ($62.2\%$) and improves CIFAR-100 ($+1.6$\,pp).
  \textbf{(C1--C2) $\lambda_e$ sweep (\texttt{equi} arm, $\lambda_e=3$ on Parallel Hybrid only):} On PCam (C1), $\lambda_e=0.1$ improves CoAtNet-0 and ViT-S/16 while Hybrid stays flat. On Pets/C100 (C2), $\lambda_e=0.1$ restores Parallel Hybrid while monolithic backbones still drop sharply.}
  \label{fig:fig9}
\end{figure}

We run three controlled interventions on the exact same $f=0.01$ splits and seeds (Figure~\ref{fig:fig9}, Tables~\ref{tab:t2_buffer_int} and~\ref{tab:t2_flip_int}).

\begin{table}[tbp]
\centering
\caption{Attachment-point intervention on Parallel Hybrid at $f=0.01$ ($D_4$, 3-seed mean $\pm$ std). In \texttt{both}, \texttt{fused} keeps $\lambda_e=1$ and each branch adds $\lambda_e=1$, whereas \texttt{fused} ($\lambda_e=3$) matches the total weight on \texttt{fused} alone.}
\label{tab:t2_buffer_int}
\footnotesize
\setlength{\tabcolsep}{3.4pt}
\begin{tabular}{@{}llccccc@{}}
\toprule
\textbf{Dataset} & \textbf{Config} & \shortstack{\textbf{Equi}\\ \textbf{Acc (\%)}} & \shortstack{\textbf{AE}\\ \textbf{Acc (\%)}} & \shortstack{\texttt{cnn\_br}\\ $\Dpc$ (E/AE)} & \shortstack{\texttt{vit\_br}\\ $\Dpc$ (E/AE)} & \shortstack{\texttt{fused}\\ $\Dpc$ (E/AE)} \\
\midrule
\multirow{3}{*}{\shortstack[l]{Pets\\($n=37$)}}
 & \texttt{fused} ($\lambda_e=1$)   & $37.58 \pm 4.35$ & $\mathbf{44.82 \pm 5.77}$ & .640 / .666 & .239 / .256 & .047 / .028 \\
 & \texttt{fused} ($\lambda_e=3$)   & $\mathbf{37.82 \pm 0.81}$ & $36.92 \pm 3.99$ & .617 / .663 & .217 / .236 & .042 / .025 \\
 & \texttt{both} ($1{+}1{+}1$)      & $8.20 \pm 0.62$  & $11.82 \pm 1.14$ & \textbf{.156 / .067} & \textbf{.019 / .002} & .025 / .003 \\
\midrule
\multirow{3}{*}{\shortstack[l]{C100\\($n=500$)}}
 & \texttt{fused} ($\lambda_e=1$)   & $\mathbf{44.63 \pm 0.42}$ & $\mathbf{43.03 \pm 1.24}$ & .706 / .720 & .236 / .211 & .048 / .019 \\
 & \texttt{fused} ($\lambda_e=3$)   & $41.49 \pm 1.04$ & $42.07 \pm 1.14$ & .708 / .713 & .202 / .174 & .037 / .014 \\
 & \texttt{both} ($1{+}1{+}1$)      & $32.99 \pm 1.34$ & $29.76 \pm 0.52$ & \textbf{.032 / .030} & \textbf{.021 / .006} & .017 / .004 \\
\bottomrule
\end{tabular}
\end{table}

\begin{table}[tbp]
\centering
\caption{True-symmetry (\texttt{hflip}, \texttt{t2\_flip}) vs.\ misspecified ($D_4$) control at $f=0.01$ (3-seed mean $\pm$ std accuracy in \%).}
\label{tab:t2_flip_int}
\footnotesize
\setlength{\tabcolsep}{3.0pt}
\begin{tabular}{@{}llccccc@{}}
\toprule
\textbf{Dataset} & \textbf{Backbone} & \textbf{None} & \textbf{Flip Aug} & \textbf{Flip Equi} & \textbf{Flip AE} & \textbf{$D_4$ AE} \\
\midrule
\multirow{3}{*}{\shortstack[l]{Pets\\($1$/cls)}}
 & Par.\ Hyb. & $62.06 \pm 2.48$ & $62.20 \pm 1.96$ & $49.28 \pm 0.94$ & $\mathbf{62.15 \pm 2.43}$ & $44.82 \pm 5.77$ \\
 & CoAtNet-0  & $48.83 \pm 4.74$ & $48.75 \pm 5.41$ & $9.32 \pm 1.14$  & $25.47 \pm 1.83$ & $15.11 \pm 2.54$ \\
 & ViT-S/16   & $32.10 \pm 1.58$ & $32.23 \pm 1.68$ & $15.23 \pm 1.02$ & $18.17 \pm 1.95$ & $11.32 \pm 0.51$ \\
\midrule
\multirow{3}{*}{\shortstack[l]{C100\\($5$/cls)}}
 & Par.\ Hyb. & $56.42 \pm 1.65$ & $55.08 \pm 0.60$ & $52.52 \pm 0.91$ & $\mathbf{57.98 \pm 0.77}$ & $43.03 \pm 1.24$ \\
 & CoAtNet-0  & $53.36 \pm 0.44$ & $53.77 \pm 0.98$ & $30.55 \pm 0.81$ & $43.91 \pm 0.77$ & $26.31 \pm 0.30$ \\
 & ViT-S/16   & $51.11 \pm 1.33$ & $51.53 \pm 1.01$ & $39.12 \pm 0.70$ & $47.27 \pm 0.92$ & $30.16 \pm 1.00$ \\
\bottomrule
\end{tabular}
\end{table}

\begin{enumerate}[leftmargin=1.5em,itemsep=3pt]
  \item \textbf{Causal test of branch vs.\ bridge attachment (Table~\ref{tab:t2_buffer_int}, Figure~\ref{fig:fig9}A):} In \texttt{t2\_phi\_both}, \texttt{fused} keeps $\lambda_e=1$ and each branch (\texttt{cnn\_branch}, \texttt{vit\_branch}) adds $\lambda_e=1$, whereas \texttt{t2\_le3\_ours} puts the exact same total weight ($\lambda_e=3$) on \texttt{fused} alone. Two conclusions follow directly. First, ResNet-50 \texttt{layer3} has no hard defect floor: targeting it directly drives \texttt{cnn\_branch} down to $0.03$--$0.16$. Second, it is constraining the pretrained branches, not the total loss weight, that collapses accuracy. At matched total weight, \texttt{fused} ($\lambda_e=3$) leaves \texttt{cnn\_branch} at $0.62$--$0.71$ and stays within $8$\,pp of $\lambda_e=1$, whereas \texttt{both} drives both branches down (\texttt{cnn\_branch} $0.03$--$0.16$, \texttt{vit\_branch} $0.002$--$0.02$) and loses a further $25$--$30$\,pp on Pets and $8.5$--$12.3$\,pp on CIFAR-100 relative to that matched control, down to monolithic ViT-S/16 and CoAtNet-0. Because both branches are constrained together, this test does not separate the CNN branch's role from the ViT branch's.
  \item \textbf{True-symmetry control (\texttt{t2\_flip}, Table~\ref{tab:t2_flip_int}, Figure~\ref{fig:fig9}B):} Replacing $D_4$ with horizontal flip on $1\%$ Pets and CIFAR-100 keeps every backbone within $1.4$\,pp of \texttt{none} under pure \texttt{Flip Aug} (confirming \texttt{hflip} is a valid symmetry). Yet under \texttt{Flip Equi} and \texttt{Flip AE}, monolithic CoAtNet-0 and ViT-S/16 still degrade sharply, whereas Parallel Hybrid \texttt{Flip AE} holds $62.15\%$ on Pets ($171\times$ lower $\Dpc^{\mathrm{hflip}}$ relative to \texttt{none}) and gains $+1.56$\,pp ($57.98\%$, $59\times$ lower defect relative to \texttt{none}) on CIFAR-100. Two factors therefore contribute to $1\%$-label degradation: a false-symmetry hit ($D_4$ vs.\ \texttt{hflip} costs a further $7$--$18$\,pp across models) and a symmetry-independent low-label hit on monolithic backbones. Because we did not save intermediate checkpoints, we did not directly measure weight drift over training. However, three pieces of evidence ($100\%$ training accuracy with $\Lce \approx 0$ by step $400$--$600$, damage persisting at $\lambda_e=0.1$, and degradation occurring even under true \texttt{hflip}) point to post-saturation backbone drift as the most likely explanation.
  \item \textbf{$\lambda_e$ sensitivity sweep (Figure~\ref{fig:fig9}C):} Sweeping $\lambda_e \in \{0, 0.1, 0.3, 1.0\}$ across ViT-S/16, CoAtNet-0, and Parallel Hybrid (plus $\lambda_e = 3.0$ on Parallel Hybrid only) on \texttt{equi} reveals a sharp architectural split. On true-$D_4$ PCam ($f=0.01$), $\lambda_e = 0.1$ improves CoAtNet-0 ($86.28\% \to 88.45\%$, $+2.2$\,pp) and ViT-S/16 ($87.13\% \to 88.35\%$, $+1.2$\,pp), while Parallel Hybrid stays flat ($87.14\% \to 87.12\%$). On false-$D_4$ Pets and CIFAR-100 ($f=0.01$), reducing $\lambda_e$ from $1.0 \to 0.1$ restores Parallel Hybrid to $55.88\%$ on Pets ($+18.3$\,pp, $90\%$ of \texttt{none}, $16.5\times$ lower $\Dpc^{D_4}$ than \texttt{none} and $14.6\times$ lower than $D_4$ \texttt{aug}) and $51.65\%$ on CIFAR-100 ($+7.0$\,pp, $+6.9$\,pp above $D_4$ \texttt{aug}, raising $r_{45}$ from $40.0\%$ to $45.2\%$). Monolithic CoAtNet-0 and ViT-S/16, however, still drop $12$--$29$\,pp even at $\lambda_e = 0.1$: simply lowering $\lambda_e$ does not fix monolithic backbones once $\Lce$ saturates.
\end{enumerate}

\subsection{Discrete-to-Continuous Transfer}
\label{sec:t2_cont}

Across the $720$-run Tier-2 grid, enforcing discrete $D_4$ equivariance also generalizes to continuous transformations (Figure~\ref{fig:fig7}A--B in Appendix~\ref{app:extra}). On PCam ($f=0.1$, mean over the four non-ResNet backbones), \texttt{augequi} outperforms \texttt{aug} at every strictly unseen continuous angle ($15^\circ$: $88.8\%$ vs.\ $88.2\%$, $30^\circ$: $88.5\%$ vs.\ $87.6\%$, and $45^\circ$: $88.6\%$ vs.\ $87.8\%$). ResNet-50 alone goes the other way by $0.2$--$0.5$\,pp, and the five-backbone mean still favors \texttt{augequi} at every angle. At $f=1.0$ across all five backbones, \texttt{augequi} lowers continuous $\LEE_{\mathrm{rot}}$ to $0.33\times$--$0.70\times$ of \texttt{none} and simultaneously cuts completely untrained continuous translation error $\LEE_{\mathrm{trans}}$ to $0.42\times$--$0.73\times$, whereas $D_4$ \texttt{aug} increases Pets $\LEE_{\mathrm{rot}}$ to $1.35\times$ (at $f=0.01$, continuous $\LEE$ can be noisy due to sharp softmax slopes on tiny splits). Appendix~\ref{app:extra} additionally verifies that per-channel pooled defect $\Dpool^{\mathrm{pc}}$ tracks output disagreement more closely than $\Dpc$, and documents a $6\times$--$40\times$ channel de-concentration side effect on pretrained MaxViT-T.

% ============================================================================
% SECTION 7: RELATED WORK
% ============================================================================
\FloatBarrier
\section{Related Work}
\label{sec:related}

\paragraph{Hard equivariance, inference-time adaptation, and soft relaxations.}
Group-equivariant CNNs \citep{cohen2016group} and steerable $E(2)$-CNNs \citep{weiler2019general} achieve exact equivariance through weight tying, excelling from scratch on symmetric domains \citep{veeling2018rotation}, consistent with our \texttt{FlipGCNN} control, while classical sampling studies \citep{azulay2019deep,zhang2019making} show why un-antialiased striding breaks shift equivariance in standard CNNs. For pretrained backbones, \emph{Equi-tuning} \citep{basu2023equituning} enforces exact equivariance via orbit averaging at inference ($|G|\times$ inference cost), while \emph{learned canonicalization} and \emph{Equivariant Adaptation} \citep{kaba2023equivariance,mondal2023equivariant} prepend an auxiliary canonicalizer network. Soft regularization \citep{finzi2021residual,wang2022approximately,benton2020learning,romero2022learning,kim2023regularizing} sits at the $1\times$-inference compute point, trading $\approx 2\times$ training compute for zero deployment overhead. Our low-label findings connect to feature distortion during fine-tuning \citep{kumar2022finetuning} and highlight the complementary value of adaptive symmetry-weight tuning \citep{kim2023regularizing}.

\paragraph{Soft equivariance losses, equivariant SSL, and collapse.}
\citet{bruintjes2023what} showed that data augmentation increases learned equivariance in intermediate layers, while \citet{moskalev2023genuine} showed that augmentation-induced invariance is incomplete and strengthened by explicit regularization. Our Tier-2 grid quantifies this gap across five pretrained backbones ($18.6\%$ vs.\ $93.7\%$--$96.0\%$ median defect reduction). In self-supervised learning, EquiMod \citep{devillers2023equimod} and Split Invariant--Equivariant representations (SIE, \citealp{garrido2023sie}) learn equivariant latent predictors alongside invariance objectives, whereas we penalize direct spatial-map equivariance under an analytical group action $\rho_g$ in supervised training. In form, $\Lequi^{\mathrm{channel}}$ is closest to Barlow Twins' per-dimension standardization \citep{zbontar2021barlow}, extended to spatial feature maps with shared-pattern removal, pattern/pooled splitting, and a live student denominator. Relative to SER \citep{lee2026ser}, which applies patch-wise NT-Xent through a $512$-d projector on intermediate ViT tokens during SSL, we expose three variance-normalizer exploits paralleling SSL collapse \citep{chen2021exploring,bardes2022vicreg}, compare SER's loss directly at $\Phi$, and study supervised pretrained fine-tuning under low-label and misspecified regimes.

\paragraph{Hybrid CNN--ViT architectures and diagnostics.}
Convolutional inductive biases and self-attention have been combined via convolutional token projections (CvT, \citealp{wu2021cvt}), conditional positional encodings (CPVT, \citealp{chu2023cpvt}), serial stages (CoAtNet, \citealp{dai2021coatnet}), interleaved blocks (MaxViT, \citealp{tu2022maxvit}), and parallel dual streams with bidirectional bridges (Conformer, \citealp{peng2021conformer}, and Mobile-Former, \citealp{chen2022mobileformer}), alongside analyses of attention--convolution equivalence \citep{cordonnier2020relationship} and padding cues \citep{islam2020much}. In contrast to Conformer and Mobile-Former, which couple their streams in every block and are pretrained jointly from scratch, our decoupled late-fusion spatial cross-attention bridge joins two intact backbones (off-the-shelf pretrained ones in Tier~2), enabling PE-free shift transfer (Tier~1) and one-sided buffering (Tier~2). On diagnostics, we build on linear mappings \citep{lenc2015understanding}, group-theoretic augmentation analysis \citep{chen2020jmlr}, Lie-derivative error \citep{gruver2023lie}, spectral effective rank (RankMe, \citealp{garrido2023rankme}), and recent equivariance scores \citep{lee2026ser,lin2026seis}.

% ============================================================================
% SECTION 8: LIMITATIONS, PRACTICAL GUIDELINES, AND CONCLUSION
% ============================================================================
\section{Limitations, Practical Guidelines, and Conclusion}
\label{sec:conclusion}

\subsection{Limitations}

\begin{enumerate}[leftmargin=1.5em,itemsep=2pt]
  \item \textbf{Training vs.\ inference compute:} Full-batch paired views require $\approx 2\times$ training FLOPs (H100 wall-clock $1.17\times$--$1.85\times$) vs.\ SER's sub-batched $\approx 1.008\times$ \citep{lee2026ser}, while keeping inference cost at $1\times$ (vs.\ $|G|\times$ for Equi-tuning, \citealp{basu2023equituning}). Sub-batching $\Lequi^{\mathrm{channel}}$ is left to future work.
  \item \textbf{From-scratch CNNs favor regular-representation G-CNNs:} Under exact known flip symmetry on CIFAR-10 from scratch, \texttt{FlipGCNN} beats soft-regularized SmallCNN by $1.4$--$2.6$\,pp. Soft regularization's value lies in pretrained, attention, and hybrid models and uncertain symmetries.
  \item \textbf{No intermediate checkpoints or $\kappa$ sweep:} Because we did not save intermediate Tier-2 checkpoints or vary the learning-rate ratio $\kappa = \eta_{\mathrm{new}}/\eta_{\mathrm{pre}}$, both post-saturation drift and differential-LR routing remain well-supported explanations rather than directly measured trajectories.
  \item \textbf{Dual-backbone ($37.9\mathrm{M}$) and monolithic-adapter confound, plus fixed-step fine-tuning:} While Table~\ref{tab:t2_buffer_int} causally isolates attachment inside Parallel Hybrid, cross-backbone comparisons still pair a $37.9\mathrm{M}$ dual-pretrained hybrid (the only Tier-2 model with a freshly initialized spatial module at $\kappa=10$ before $\Phi$) against $21.7\mathrm{M}$--$30.2\mathrm{M}$ single backbones. Whether equipping a monolithic backbone such as ViT-S/16 with a freshly initialized post-backbone spatial adapter at $\kappa=10$ yields similar buffering without dual-stream features remains an open control. In addition, all Tier-2 runs use a fixed $2{,}000$-step budget without early stopping (\texttt{val\_n=0}), so early stopping may partially mitigate $1\%$-label monolithic drift.
  \item \textbf{Images-per-class, Tier-2 implementation, and SER confounds:} Our true-$D_4$ datasets (EuroSAT $21.6$/cls, PCam $1{,}311$/cls) have far more samples per class at $f=0.01$ than our misspecified-$D_4$ datasets (Pets $1$/cls with within-batch duplication, CIFAR-100 $5$/cls). The \texttt{t2\_flip} control isolates symmetry validity at matched sample density, but testing $1$--$5$/cls on true-$D_4$ tasks remains future work. In addition, double-batch forwarding in Tier~2 mixes clean and transformed BatchNorm statistics in BN-bearing backbones, Tier-2 Parallel Hybrid's zero-padded fusion convs introduce boundary static templates ($\FixFrac \in [0.28, 0.60]$), and our SER baseline is evaluated only in Tier~1 at its published $\lambda=0.5$.
  \item \textbf{Live-denominator variance growth, residual rank collapse, and stop-gradient verification:} Per Proposition~\ref{prop:hacking}(c), live denominators prevent radial collapse while inducing $\mathrm{VarRatio} > 1$ growth ($1.3\times$--$5.9\times$ on CNN/ViT, up to $53\times$--$67\times$ on Tier-1 Parallel Hybrid), and in Tier~2 isolated pretrained seeds on Parallel Hybrid and ResNet-50 can still show reduced $\EffCh$ under the mean-coupled floor. Stop-gradient collapse was verified empirically only on toy/small runs, and marginal per-channel variance normalization does not by itself rule out live equivariant carriers or cross-channel spectral rank collapse.
\end{enumerate}

\subsection{Practical Guidelines}

\begin{itemize}[leftmargin=1.5em,itemsep=2pt]
  \item \textbf{Audit $\Dpc$, $\EffCh$, and $\FixFrac$ jointly:} Never trust a single global equivariance loss or $\Dpat$ score. Use $\Lequi^{\mathrm{channel}}$ with a live denominator and linear warmup ramp ($T_{\mathrm{ramp}} \approx 0.3 T$).
  \item \textbf{Attach soft equivariance late, not to early filters or branches:} Preserve mirror-paired early representations and regularize only the final pre-pooling feature map $\Phi$.
  \item \textbf{Do not impose a false symmetry:} When $G$ holds physically, use \texttt{augequi} (or \texttt{equi} with $\lambda_e \in [0.1, 1.0]$ at low label counts). Do not impose a misspecified symmetry. If rotational robustness is required on an upright task anyway, clean-view \texttt{equi} costs less upright accuracy than \texttt{aug} once labels are not scarce (though it still trails plain fine-tuning slightly, and at $1\%$ labels \texttt{equi} is the worst arm on monolithic backbones).
  \item \textbf{Buffer pretrained backbones when labels are scarce:} Routing $\Lequi^{\mathrm{channel}}$ through a freshly initialized fusion bridge \emph{together with augmentation} (\texttt{augequi}) preserves or improves accuracy under true flip symmetry at $1$--$5$ images/class (Pets $62.2\%$ vs.\ $62.1\%$, CIFAR-100 $58.0\%$ vs.\ $56.4\%$), whereas \texttt{equi} alone still costs $4$--$13$\,pp. Under a misspecified group, buffering reduces, but does not eliminate, accuracy loss (and testing a standalone post-backbone spatial adapter on monolithic models is a natural practical variant).
\end{itemize}

\subsection{Conclusion}

Reliable soft equivariance regularization requires closing normalizer exploits at the objective level, attaching the constraint late enough to preserve oriented early features, and matching both the symmetry group and architectural buffering to the fine-tuning data regime. By pairing $\Lequi^{\mathrm{channel}}$ and its diagnostic suite with controlled cross-architecture experiments and causal $1\%$-label interventions, this study provides concrete theoretical boundaries and practical recipes for shortcut-free geometric regularization in modern vision backbones.

\section*{Acknowledgments}
Computing resources for all experiments were provided by Mohammed VI Polytechnic University (UM6P). The author declares no external funding or competing financial interests.

% ============================================================================
% APPENDICES
% ============================================================================
\FloatBarrier
\appendix
\numberwithin{figure}{section}
\numberwithin{table}{section}

% ============================================================================
% APPENDIX A: PROOFS OF PROPOSITIONS
% ============================================================================
\section{Proofs of Propositions~\ref{prop:hacking} and~\ref{prop:hybrid_shift}}
\label{app:proofs}

\subsection{Proof of Proposition~\ref{prop:hacking}}
\label{app:proof_hacking}
\begin{proof}
We establish parts (a)--(d) in order.

\paragraph{Part (a).}
Under spatial flattening $\widetilde{\Phi}_c(x) = \alpha \mu_c(x)\mathbf{1}_M + R_c(x)$ with $\widetilde{W} = \alpha^{-1} W$, we have $\tilde{\mu}(x) = \alpha\mu(x)$, so $\widetilde{W}\tilde{\mu}(x) + b = z(x)$ identically, while $\tilde{R}_c = R_c$ leaves $E_{\mathrm{pat},c}(g)$, $v_c^{\mathrm{live}}$, and $\Dpc$ unchanged. By Remark~\ref{rem:split}, $\widetilde{E}_{\mathrm{tot},c}(g) = \alpha^2 E_{\mathrm{pool},c}(g) + E_{\mathrm{pat},c}(g)$ and $\Var_{x,u}(\widetilde{\Phi}_{c,u}) = \alpha^2 v_c^{\mathrm{pool}} + v_c^{\mathrm{tot}}$, giving $\SpFrac = O(\alpha^{-2}) \to 0$ and $\Lequi^{\mathrm{total}} \to \overline{E_{\mathrm{pool}}}(g)/(2\overline{v^{\mathrm{pool}}})$ (in particular, $\Lequi^{\mathrm{total}} = O(\alpha^{-2}) \to 0$ when $E_{\mathrm{pool}} = 0$).
Similarly, if there exists a channel $c^*$ with $E_{\mathrm{tot},c^*}(g) = 0$ and $v_{c^*}^{\mathrm{tot}} > 0$ while $\sum_{c \neq c^*} E_{\mathrm{pat},c}(g) > 0$, scaling $\Phi_{c^*} \mapsto \alpha \Phi_{c^*}$ with $\widetilde{W}_{:,c^*} = \alpha^{-1} W_{:,c^*}$ preserves logits and $\sum_c E_{\mathrm{tot},c}(g)$, while the denominator grows as $\Theta(\alpha^2)$, driving $\Lequi^{\mathrm{total}} = O(\alpha^{-2}) \to 0$ and $\EffCh = 1/C + O(\alpha^{-2})$ with unchanged $\Dpc$ on the remaining $C-1$ channels.

\paragraph{Part (b).}
When $|\Omega / G| \ge 2$, $\Omega$ partitions into at least two disjoint $G$-orbits $\mathcal{O}_1, \mathcal{O}_2, \dots$. Assigning positive constant $+|\mathcal{O}_2|$ on $\mathcal{O}_1$, $-|\mathcal{O}_1|$ on $\mathcal{O}_2$, and $0$ elsewhere constructs an explicit non-zero $s^* \in \R^M$ with $\sum_u s^*_u = 0$ and $\rho_g s^* = s^*$ for all $g \in G$ (conversely, if $G$ acts transitively on $\Omega$, every $G$-invariant vector is constant, so zero mean forces $s^* = 0$). Let $S \coloneqq \frac{1}{M}\|s^*\|_2^2 > 0$ and set $\widetilde{\Phi}_c(x) = \Phi_c(x) + \gamma \mathbf{1}_{c=c^*} s^*$. Since $\frac{1}{M}\sum_u s^*_u = 0$, $\tilde{\mu}_c(x) = \mu_c(x)$ for every $c, x$, preserving $z(x)$, $\Lce$, and $\Lequi^{\mathrm{split,pool}}$ identically. Because $\rho_g s^* = s^*$ is input-independent,
\[
  \widetilde{R}_{g, c^*}(x) - \rho_g \widetilde{R}_{c^*}(x)
  = \big(R_{g,c^*}(x) + \gamma s^*\big) - \big(\rho_g R_{c^*}(x) + \gamma \rho_g s^*\big)
  = R_{g,c^*}(x) - \rho_g R_{c^*}(x),
\]
so $E_{\mathrm{pat},c}(g)$ is unchanged for all $c$. Moreover, $\widetilde{R}_{c^*}(x) - \widetilde{\bar{R}}_{c^*} = R_{c^*}(x) - \bar{R}_{c^*}$, giving $\tilde{v}_c^{\mathrm{live}} = v_c^{\mathrm{live}}$ and $\Dpc(\widetilde{\Phi}; g) = \Dpc(\Phi; g)$. In contrast, $\tilde{v}_{c^*}^{\mathrm{fix}} = \frac{1}{M}\|\bar{R}_{c^*} + \gamma s^*\|_2^2 = \gamma^2 S + O(\gamma)$ and $\tilde{v}_{c^*}^{\mathrm{tot}} = v_{c^*}^{\mathrm{live}} + \tilde{v}_{c^*}^{\mathrm{fix}} = \gamma^2 S + O(\gamma)$, giving $\Dpat(\widetilde{\Phi}; g) = O(\gamma^{-2}) \to 0$, $\FixFrac(\widetilde{\Phi}) = 1 - O(\gamma^{-2})$, $\EffCh(\widetilde{\Phi}) = \frac{1}{C} + O(\gamma^{-2})$, $\Dpc / \Dpat = \Omega(\gamma^2) \to \infty$, and $\Lequi^{\mathrm{split,pat}} = O(\gamma^{-2}) \to 0$ (so $\Lequi^{\mathrm{split}} \to 0$ whenever $E_{\mathrm{pool}} = 0$).

\paragraph{Part (c).}
Expanding $\|\alpha u - \bar{u}\|_2^2 = v(\alpha^2 - 2c\alpha + 1)$ gives $\ell_{\mathrm{live}}(\alpha) = \frac{1}{2} - \frac{c}{\alpha} + \frac{1}{2\alpha^2}$ and $\ell_{\mathrm{det}}(\alpha) = \frac{1}{2}(\alpha^2 - 2c\alpha + 1)$. Differentiating yields $\ell_{\mathrm{live}}'(\alpha) = (c\alpha - 1)/\alpha^3$ and $\ell_{\mathrm{det}}'(\alpha) = \alpha - c$, so $\ell_{\mathrm{live}}'(1) = -(1-c) \le 0$ and $\ell_{\mathrm{det}}'(1) = +(1-c) \ge 0$, proving~\eqref{eq:radial_grad}. Including a detached floor $\tau > 0$ in $\ell_{\mathrm{live},\tau}(\alpha) = v(\alpha^2 - 2c\alpha + 1)/(2\alpha^2 v + \tau)$ and differentiating at $\alpha = 1$ gives
\[
  \ell_{\mathrm{live},\tau}'(1)
  = \frac{2v(1-c)(2v + \tau) - 2v(1-c)\cdot 4v}{(2v+\tau)^2}
  = \frac{2v(1-c)(\tau - 2v)}{(2v+\tau)^2},
\]
which is negative whenever $2v > \tau$ and positive when $2v < \tau$. For $\ell_{\mathrm{det}}$ along $u_t = \beta_t u$, $\bar{u}_t = \beta_t \bar{u}$ with detached denominator $2\beta_t^2 v + \epsilon$,
\[
  \|\nabla_{u_t} \ell_{\mathrm{det}}\|_2 = \frac{2\|\beta_t(u - \bar{u})\|_2}{2\beta_t^2 v + \epsilon} = \frac{2\beta_t \sqrt{2v(1-c)}}{2\beta_t^2 v + \epsilon},
\]
which attains its maximum $\sqrt{(1-c)/\epsilon}$ at $\beta_t = \sqrt{\epsilon/(2v)}$ (diverging as $\epsilon \to 0^+$ and overwhelming bounded $\nabla \Lce$ at $\epsilon = 10^{-8}$), whereas $\ell_{\mathrm{live}}'(1) < 0$ pushes $\|u\|_2$ outward whenever $c < 1$ (vanishing at $c = 1$).

\paragraph{Part (d).}
Under $\Phi_c(x) \mapsto a_c \Phi_c(x) + s_c$ ($a_c > 0$, $\rho_g s_c = s_c$): (i)~$s_c$ cancels identically from $R_{g,c} - \rho_g R_c$, $R_{g,c} - \E_x[R_{g,c}]$, $\mu_{g,c} - \mu_c$, and $\Var_x(\mu_{g,c})$, (ii)~$a_c^2$ cancels channel-by-channel in the limit $\tau_p, \tau_m \to 0^+$, and (iii)~pattern and pooled ratios separate independently. When $g\cdot x \overset{d}{=} x$, $v_c^{\mathrm{live}}(F_g) = v_c^{\mathrm{live}}(F)$ and $v_c^{\mathrm{pool}}(F_g) = v_c^{\mathrm{pool}}(F)$. Setting $Z_c = E_{\mathrm{pat},c}(g)/(2v_c^{\mathrm{live}} + \tau_p) \ge 0$ with uniform $c$, $\Lequi^{\mathrm{channel}} \le \varepsilon$ implies $\E_c[Z_c] \le \varepsilon$ (and analogously for the floored pooled average), so Markov's inequality yields $\Pr_c(Z_c > \varepsilon/\delta) \le \delta$.
\end{proof}

\subsection{Proof of Proposition~\ref{prop:hybrid_shift}}
\label{app:proof_hybrid_shift}
\begin{proof}
For $g \in T_s$, let $\Pi_g$ be the circular grid-shift permutation matrix on the $M = H'W'$ sites.
\begin{enumerate}[label=(\roman*),leftmargin=1.8em]
  \item Circular convolutions and GroupNorm in $\mathcal{F}_{\mathrm{CNN}}$ commute with $T_s$ ($\mathcal{F}_{\mathrm{CNN}}(g\cdot x) = \Pi_g \mathcal{F}_{\mathrm{CNN}}(x)$). Without positional embeddings, $\mathcal{F}_{\mathrm{ViT}}^{\mathrm{noPE}}$ and multi-head cross-attention commute with every permutation $\Pi \in S_M$ \citep{vaswani2017attention}, hence with $\Pi_g$. Thus $A_{\mathrm{c2v}}$, $A_{\mathrm{v2c}}$, channel concatenation, and the circular $3\times 3$ fusion layers all commute with $\Pi_g$, yielding $\Phi_{\mathrm{fused}}(g\cdot x) = \Pi_g \Phi_{\mathrm{fused}}(x)$ identically.
  \item For standalone $\mathcal{F}_{\mathrm{ViT}}^{\mathrm{noPE}} + \mathrm{GAP}$, $\frac{1}{M}\mathbf{1}_M^\top \Pi_\pi = \frac{1}{M}\mathbf{1}_M^\top$ for every $\pi \in S_M$, yielding strict $S_M$-invariance. In the parallel hybrid, any permutation $\pi \in S_M$ preserving all oriented adjacencies on the $H'\times W'$ torus commutes with both unit circular shifts and must therefore lie in $T_s$. Hence every $\pi \in S_M \setminus T_s$ breaks at least one \emph{oriented} adjacency between neighboring $s\times s$ patches (which patch lies to the right of, or below, which, since a reflection of patch positions preserves unoriented adjacency but not orientation, so different pixels meet across the boundary). For generic weights and inputs, since the multi-layer CNN branch has non-degenerate kernels whose receptive fields exceed $s$ and depend on cross-boundary pixels, $\mathcal{F}_{\mathrm{CNN}}(\pi\cdot x) \neq \Pi_\pi \mathcal{F}_{\mathrm{CNN}}(x)$ and a non-degenerate cross-attention bridge passes this distinction to $\Phi_{\mathrm{fused}}$, restricting exact equivariance from $S_M$ down to $T_s$.
\end{enumerate}
Together, (i) and (ii) establish the proposition.
\end{proof}

% ============================================================================
% APPENDIX B: AUXILIARY ANALYSES
% ============================================================================
\section{Auxiliary Analyses: Multi-Regime Generality, Continuous Transfer, and MaxViT Channel Utilization}
\label{app:extra}

\begin{figure}[tbp]
  \centering
  \includegraphics[width=\textwidth]{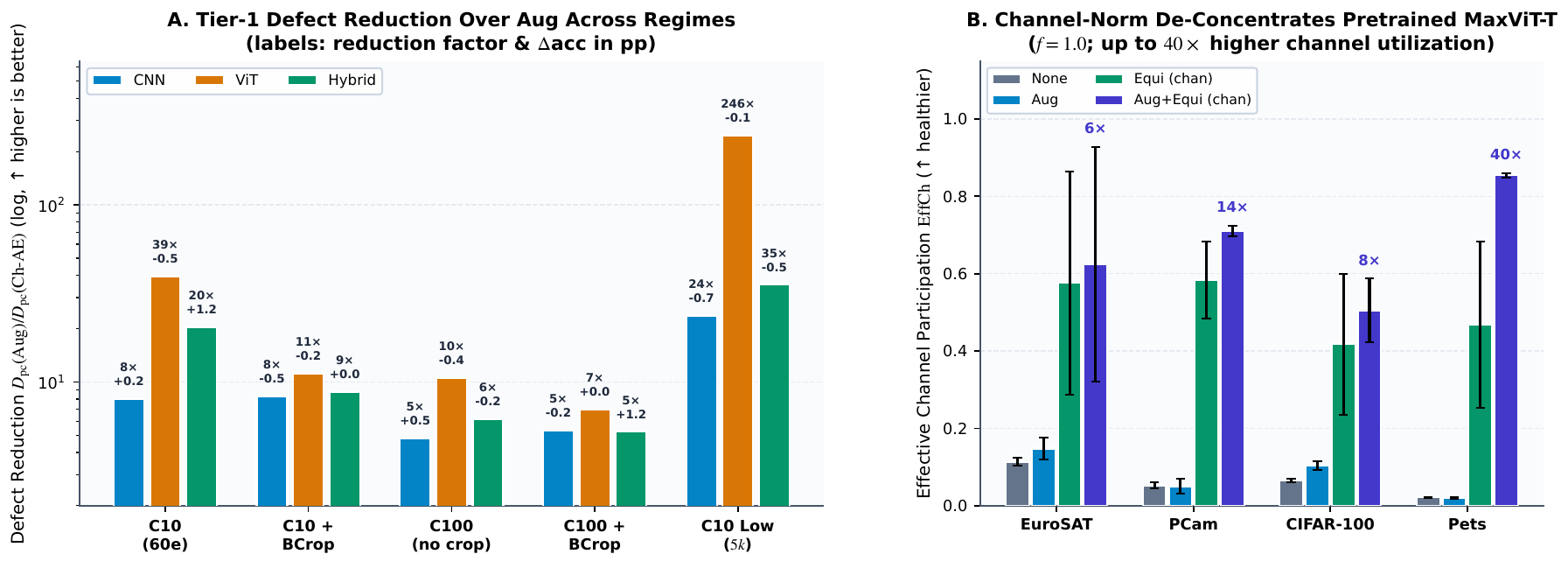}
  \caption{\textbf{Tier-1 multi-regime generality and pretrained MaxViT-T channel de-concentration.}
  \textbf{(A)} Flip defect reduction $\Dpc(\mathrm{Aug}) / \Dpc(\mathrm{Ch\text{-}AE})$ across all five Tier-1 regimes (with $\Delta\mathrm{Acc}$ vs.\ \texttt{aug} in pp below each factor).
  \textbf{(B)} On pretrained MaxViT-T ($f=1.0$), $\Lequi^{\mathrm{channel}}$ raises $\EffCh$ by $6\times$--$40\times$ across all four Tier-2 datasets.}
  \label{fig:fig8}
\end{figure}

\paragraph{Tier-1 multi-regime generality and MaxViT-T channel de-concentration.}
Figure~\ref{fig:fig8}A summarizes the flip defect reduction factor $\Dpc(\mathrm{Aug}) / \Dpc(\mathrm{Ch\text{-}AE})$ across all five Tier-1 regimes (detailed in Appendix Table~\ref{tab:t1_regimes}). On the Tier-2 side (Figure~\ref{fig:fig8}B), out-of-the-box pretrained MaxViT-T concentrates spatial variance into very few channels ($\EffCh = 0.113$ EuroSAT, $0.052$ PCam, $0.065$ CIFAR-100, and $0.021$ Pets at $f=1.0$). Because $\Lequi^{\mathrm{channel}}$ weights every channel equally by its own live variance, it raises MaxViT-T $\EffCh$ by $6\times$ (EuroSAT, $0.625$), $14\times$ (PCam, $0.711$), $8\times$ (CIFAR-100, $0.505$), and $40\times$ (Pets, $0.854$), whereas $D_4$ augmentation leaves $\EffCh \le 0.15$.

\begin{figure}[tbp]
  \centering
  \includegraphics[width=\textwidth]{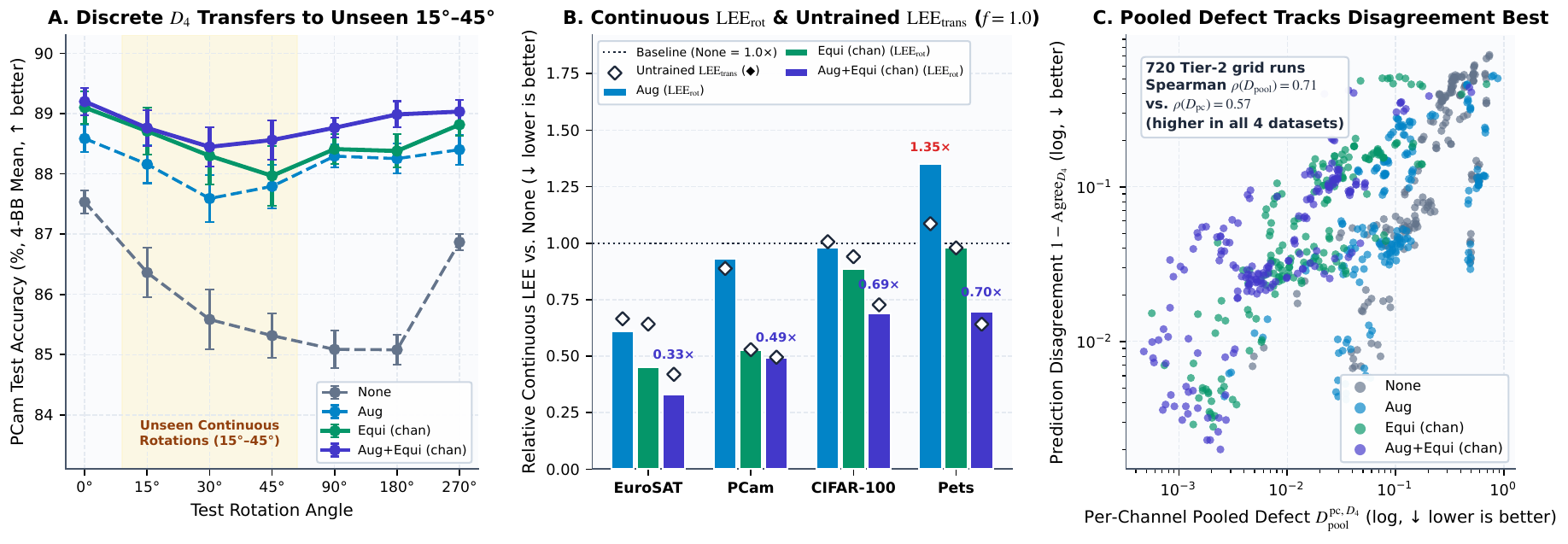}
  \caption{\textbf{Continuous out-of-group transfer and pooled-defect disagreement tracking ($720$-run Tier-2 grid).}
  \textbf{(A)} PCam ($f=0.1$, mean $\pm$ SEM over the four non-ResNet backbones) across discrete $D_4$ and strictly unseen $15^\circ$--$45^\circ$ rotations.
  \textbf{(B)} Geometric-mean relative $\LEE_{\mathrm{rot}}$ (bars) and untrained $\LEE_{\mathrm{trans}}$ (diamonds) at $f=1.0$ (\texttt{none} $= 1.0\times$).
  \textbf{(C)} Per-channel pooled defect $\Dpool^{\mathrm{pc},D_4}$ vs.\ prediction disagreement $1 - \Agr_{D_4}$ across all $720$ grid runs ($\rho = 0.71$ vs.\ $\Dpc$'s $0.57$, higher in all four datasets).}
  \label{fig:fig7}
\end{figure}

\paragraph{Angular harmonic intuition for continuous transfer.}
Expanding $f_k(R_\theta\cdot x) = \sum_{m \in \mathbb{Z}} \hat{f}_{k,m}(x) e^{im\theta}$ on $SO(2)$ and averaging over the continuous rotation orbit $\theta \sim \mathrm{Uniform}[0, 2\pi)$ (equivalently, under an $SO(2)$-invariant input distribution $\mathcal{D}$), Parseval's identity gives $\LEE_{\mathrm{rot}}(f) = \frac{1}{K}\E_x[\sum_{k,m} m^2 |\hat{f}_{k,m}(x)|^2]$ \citep{gruver2023lie}. Exact invariance under $C_4 \subset D_4$ across the orbit zeroes all angular harmonics $m \not\equiv 0 \pmod 4$, suppressing the dominant low-order modes $m \in \{\pm 1, \pm 2, \pm 3\}$ and motivating the unseen $15^\circ$--$45^\circ$ accuracy and $\LEE_{\mathrm{rot}}$ transfer in Figure~\ref{fig:fig7}A--B.

\paragraph{Pooled defect vs.\ output disagreement.}
For a bare linear head $p(x) = \softmax(W\mu(x) + b)$ (as in Tier~1), the softmax Jacobian satisfies $\|\diag(p) - pp^\top\|_{\op} \le \tfrac{1}{2}$ (for a unit vector $v$, $v^\top(\diag(p) - pp^\top)v = \Var_{i\sim p}(v_i) \le \tfrac{1}{4}(\max_i v_i - \min_i v_i)^2 \le \tfrac{1}{2}$ by Popoviciu's inequality), so the mean-value inequality gives $\|p(g\cdot x) - p(x)\|_2^2 \le \frac{1}{4}\|W\|_{\op}^2 \|\mu(g\cdot x) - \mu(x)\|_2^2$. Taking expectations and bounding each active channel error $E_{\mathrm{pool},c}(g) = 2v_c^{\mathrm{pool}} D_{\mathrm{pool},c}(g)$ by $v_{\max}^{\mathrm{pool}} = \max_{c \in \mathcal{C}_{\mathrm{act}}^{\mathrm{pool}}} v_c^{\mathrm{pool}}$ links probability discrepancy directly to $\Dpool^{\mathrm{pc}}$~\eqref{eq:defects}:
\begin{equation}
  \E_x\!\left[\|p(g\cdot x) - p(x)\|_2^2\right]
  \le \frac{1}{2}\,|\mathcal{C}_{\mathrm{act}}^{\mathrm{pool}}|\,\|W\|_{\op}^2 v_{\max}^{\mathrm{pool}}\,\Dpool^{\mathrm{pc}}(\Phi; g)
  + \frac{1}{4}\|W\|_{\op}^2 \sum_{c \notin \mathcal{C}_{\mathrm{act}}^{\mathrm{pool}}} E_{\mathrm{pool},c}(g).
  \label{eq:softmax_bound}
\end{equation}
(Tier~2 inserts a \texttt{LayerNorm} before \texttt{Linear}, whose local Lipschitz constant scales inversely with $\sqrt{\Var(\mu) + \epsilon_{\mathrm{LN}}}$.) This upper bound motivates why $\Dpool^{\mathrm{pc}}$ rather than spatial pattern defect $\Dpc$ should track classifier disagreement $1 - \Agr_{D_4}$ (note that an upper bound does not predict a regression slope, and within individual training arms the empirical log-log slope varies from $0.67$ to $1.02$). Across the $720$-run Tier-2 grid (Figure~\ref{fig:fig7}C), $\Dpool^{\mathrm{pc},D_4}$ tracks $1 - \Agr_{D_4}$ better than $\Dpc^{D_4}$ overall (Spearman $\rho = 0.71$ vs.\ $0.57$) and matches or exceeds it within every dataset: EuroSAT ($0.66$ vs.\ $0.57$), PCam ($0.76$ vs.\ $0.75$), CIFAR-100 ($0.83$ vs.\ $0.75$), and Pets ($0.87$ vs.\ $0.82$).

% ============================================================================
% APPENDIX C: TIER-1 HARD, BOUNDARY & MULTI-REGIME CONTROLS
% ============================================================================
\section{Tier-1 Hard, Boundary, and Multi-Regime Controls}
\label{app:tables}

Full per-seed CSV tables (summaries, stage diagnostics, and training logs) and code are available at \url{https://github.com/ana55e/equivariance-shortcuts}. Tables~\ref{tab:t1_hard_boundary} and~\ref{tab:t1_regimes} report the complete 3-seed summaries of the Tier-1 hard, G-CNN, attachment, boundary, and multi-regime controls referenced in Section~\ref{sec:tier1}.

\begin{table}[!htbp]
\centering
\caption{Tier-1 60-epoch CIFAR-10 hard-symmetry, regular-representation G-CNN (\texttt{gflip}), hybrid attachment ($\phi$), and zero-fill shift boundary controls (3-seed mean $\pm$ std). Soft AE rows use $\Lequi^{\mathrm{channel}}$.}
\label{tab:t1_hard_boundary}
\footnotesize
\setlength{\tabcolsep}{3.2pt}
\begin{tabular}{@{}lllcccccc@{}}
\toprule
\textbf{Study} & \textbf{Arch} & \textbf{Control / Arm} & \textbf{Acc (\%)} & $\Dpc^{\mathrm{fl}}$ & $\Dpc^{\mathrm{s4}}$ & $\Agr_{\mathrm{fl}}$ & $\Agr_{\mathrm{s4}}$ & $\EffCh$ \\
\midrule
\multirow{6}{*}{\shortstack[l]{C10 50k\\Hard}}
 & CNN     & \texttt{hardflip} (Mirror) & $77.12 \pm 0.75$ & 0.0000 & 0.0000 & 100.0 & 100.0 & 0.744 \\
 & \textbf{G-CNN} & \texttt{gflip} (reg.\ rep) & $\mathbf{81.97 \pm 0.19}$ & 0.0000 & 0.0000 & 100.0 & 100.0 & 0.792 \\
 & ViT     & \texttt{hardflip} (Mirror) & $69.84 \pm 0.72$ & 0.0000 & 0.3015 & 100.0 &  78.1 & 0.880 \\
 & Hybrid  & \texttt{hardflip} (Mirror) & $74.76 \pm 0.51$ & 0.0000 & 0.2534 & 100.0 &  87.2 & 0.763 \\
 & ViT     & \texttt{hardshift} (no PE) & $62.55 \pm 0.60$ & 0.6497 & 0.0000 &  65.8 & 100.0 & 0.899 \\
 & Hybrid  & \texttt{hardshift} (no PE) & $75.04 \pm 0.83$ & 0.6277 & 0.0000 &  73.6 & 100.0 & 0.788 \\
\midrule
\multirow{2}{*}{\shortstack[l]{C10 $\phi$\\Ablation}}
 & Hybrid & Flip AE ($\phi=\mathrm{fused}$) & $\mathbf{81.95 \pm 0.26}$ & 0.0214 & 0.0396 & 91.0 & 93.4 & 0.958 \\
 & Hybrid & Flip AE ($\phi=\mathrm{both}$)  & $78.65 \pm 0.42$ & 0.0090 & 0.0927 & 95.7 & 89.2 & 0.938 \\
\midrule
\multirow{4}{*}{\shortstack[l]{C10\\Zero-Fill}}
 & ViT    & Shift Aug        & $73.80 \pm 0.23$ & 0.5432 & 0.0819 & 76.7 & 89.6 & 0.889 \\
 & ViT    & Shift AE (ch)    & $72.29 \pm 0.39$ & 0.4172 & 0.0114 & 75.5 & 94.4 & 0.945 \\
 & Hybrid & Shift Aug        & $77.08 \pm 0.49$ & 0.5789 & 0.0264 & 75.3 & 98.1 & 0.723 \\
 & Hybrid & Shift AE (ch)    & $\mathbf{77.11 \pm 0.08}$ & 0.4789 & 0.0010 & 75.0 & 99.4 & 0.773 \\
\bottomrule
\end{tabular}
\end{table}

\begin{table}[!htbp]
\centering
\caption{Tier-1 multi-regime controls (3-seed mean $\pm$ std): C10 \texttt{bcrop} (60 epochs), C100 \texttt{bcrop} (60 epochs), and C10 $5\mathrm{k}$ low-data (\textbf{300 epochs}, deterministic $500$/cls subset). Soft AE rows use $\Lequi^{\mathrm{channel}}$.}
\label{tab:t1_regimes}
\scriptsize
\setlength{\tabcolsep}{3.0pt}
\renewcommand{\arraystretch}{0.95}
\begin{tabular}{@{}lllcccccc@{}}
\toprule
\textbf{Regime} & \textbf{Arch} & \textbf{Arm / Control} & \textbf{Acc (\%)} & $\Dpc^{\mathrm{fl}}$ & $\Dpc^{\mathrm{s4}}$ & $\Agr_{\mathrm{fl}}$ & $\Agr_{\mathrm{s4}}$ & $\EffCh$ \\
\midrule
\multirow{15}{*}{\shortstack[l]{C10\\\texttt{bcrop}\\(60 ep)}}
 & CNN     & None                       & $82.65 \pm 0.24$ & 0.3896 & 0.0000 &  86.7 & 100.0 & 0.775 \\
 & CNN     & Flip Aug                   & $83.38 \pm 0.49$ & 0.2714 & 0.0000 &  89.8 & 100.0 & 0.776 \\
 & CNN     & Flip AE (ch)               & $82.91 \pm 0.13$ & 0.0327 & 0.0000 &  94.4 & 100.0 & 0.893 \\
 & CNN     & \texttt{hardflip} (Mirror) & $79.38 \pm 0.30$ & 0.0000 & 0.0000 & 100.0 & 100.0 & 0.768 \\
 & \textbf{G-CNN} & \texttt{gflip} (reg.\ rep) & $\mathbf{85.54 \pm 0.33}$ & 0.0000 & 0.0000 & 100.0 & 100.0 & 0.781 \\
 & ViT     & None                       & $81.72 \pm 0.09$ & 0.1788 & 0.0820 &  91.5 &  92.3 & 0.910 \\
 & ViT     & Flip Aug                   & $81.56 \pm 0.56$ & 0.0788 & 0.0791 &  94.8 &  92.2 & 0.907 \\
 & ViT     & Flip AE (ch)               & $81.39 \pm 0.33$ & 0.0070 & 0.0525 &  97.8 &  92.5 & 0.958 \\
 & ViT     & \texttt{hardflip} (Mirror) & $79.31 \pm 0.51$ & 0.0000 & 0.0884 & 100.0 &  91.1 & 0.903 \\
 & ViT     & \texttt{hardshift} (no PE) & $74.36 \pm 0.33$ & 0.2285 & 0.0000 &  87.6 & 100.0 & 0.889 \\
 & Hybrid  & None                       & $83.85 \pm 0.37$ & 0.3633 & 0.0385 &  85.3 &  97.7 & 0.719 \\
 & Hybrid  & Flip Aug                   & $85.38 \pm 0.46$ & 0.2224 & 0.0465 &  89.7 &  97.6 & 0.696 \\
 & Hybrid  & Flip AE (ch)               & $85.39 \pm 0.59$ & 0.0253 & 0.0095 &  92.6 &  97.2 & 0.965 \\
 & Hybrid  & \texttt{hardflip} (Mirror) & $81.66 \pm 0.32$ & 0.0000 & 0.0449 & 100.0 &  96.6 & 0.753 \\
 & Hybrid  & \texttt{hardshift} (no PE) & $83.13 \pm 0.34$ & 0.3731 & 0.0000 &  84.1 & 100.0 & 0.759 \\
\midrule
\multirow{6}{*}{\shortstack[l]{C100\\\texttt{bcrop}\\(60 ep)}}
 & CNN    & Flip Aug       & $51.74 \pm 0.24$ & 0.1764 & 0.0000 & 79.8 & 100.0 & 0.863 \\
 & CNN    & Flip AE (ch)   & $51.58 \pm 0.04$ & 0.0332 & 0.0000 & 88.8 & 100.0 & 0.915 \\
 & ViT    & Flip Aug       & $54.75 \pm 0.28$ & 0.0872 & 0.0778 & 88.8 &  82.7 & 0.979 \\
 & ViT    & Flip AE (ch)   & $\mathbf{54.77 \pm 0.48}$ & 0.0125 & 0.0700 & 94.9 &  82.5 & 0.985 \\
 & Hybrid & Flip Aug       & $51.99 \pm 0.46$ & 0.1574 & 0.0740 & 77.0 &  87.7 & 0.864 \\
 & Hybrid & Flip AE (ch)   & $53.17 \pm 0.45$ & 0.0301 & 0.0204 & 84.4 &  88.5 & 0.977 \\
\midrule
\multirow{15}{*}{\shortstack[l]{C10 $5\mathrm{k}$\\Low\\(300 ep)}}
 & CNN     & None                       & $60.03 \pm 0.53$ & 0.5681 & 0.0000 &  71.6 & 100.0 & 0.757 \\
 & CNN     & Flip Aug                   & $61.48 \pm 0.51$ & 0.2824 & 0.0000 &  83.5 & 100.0 & 0.775 \\
 & CNN     & Flip AE (ch)               & $60.80 \pm 0.82$ & 0.0119 & 0.0000 &  94.5 & 100.0 & 0.899 \\
 & CNN     & \texttt{hardflip} (Mirror) & $58.55 \pm 0.89$ & 0.0000 & 0.0000 & 100.0 & 100.0 & 0.771 \\
 & \textbf{G-CNN} & \texttt{gflip} (reg.\ rep) & $\mathbf{62.77 \pm 1.06}$ & 0.0000 & 0.0000 & 100.0 & 100.0 & 0.846 \\
 & ViT     & None                       & $50.36 \pm 0.56$ & 0.7796 & 0.2709 &  57.7 &  76.0 & 0.900 \\
 & ViT     & Flip Aug                   & $54.54 \pm 0.65$ & 0.4342 & 0.1820 &  74.7 &  81.1 & 0.920 \\
 & ViT     & Flip AE (ch)               & $54.40 \pm 0.94$ & 0.0018 & 0.0372 &  97.0 &  83.9 & 0.964 \\
 & ViT     & \texttt{hardflip} (Mirror) & $51.00 \pm 0.24$ & 0.0000 & 0.2129 & 100.0 &  79.1 & 0.911 \\
 & ViT     & \texttt{hardshift} (no PE) & $46.61 \pm 0.21$ & 0.7303 & 0.0000 &  55.6 & 100.0 & 0.917 \\
 & Hybrid  & None                       & $52.61 \pm 1.42$ & 0.6813 & 0.2323 &  61.0 &  81.4 & 0.614 \\
 & Hybrid  & Flip Aug                   & $57.68 \pm 1.33$ & 0.4164 & 0.1584 &  75.9 &  87.5 & 0.765 \\
 & Hybrid  & Flip AE (ch)               & $57.15 \pm 1.19$ & 0.0118 & 0.0235 &  91.8 &  87.0 & 0.914 \\
 & Hybrid  & \texttt{hardflip} (Mirror) & $51.49 \pm 0.39$ & 0.0000 & 0.2493 & 100.0 &  80.3 & 0.700 \\
 & Hybrid  & \texttt{hardshift} (no PE) & $52.59 \pm 1.60$ & 0.6917 & 0.0000 &  61.5 & 100.0 & 0.661 \\
\bottomrule
\end{tabular}
\end{table}

% ============================================================================
% REFERENCES
% ============================================================================
\clearpage
\bibliographystyle{plainnat}
\bibliography{references}

\end{document}